\documentclass{article}

\usepackage{microtype}
\usepackage{graphicx}
\usepackage{subcaption}
\usepackage{booktabs}
\usepackage{hyperref}

\usepackage[accepted]{icml2026}

\usepackage{amsmath}
\usepackage{amssymb}
\usepackage{mathtools}
\usepackage{amsthm}

\usepackage{multirow}
\usepackage{nicefrac}
\usepackage{xspace}
\usepackage{paralist}
\usepackage[table]{xcolor}
\usepackage{colortbl}
\usepackage{diagbox}
\usepackage{soul}
\usepackage{placeins}

\usepackage{algorithm}
\usepackage{algorithmic}

\providecommand{\RETURN}{\STATE \textbf{return}\ }
\providecommand{\TO}{\textbf{to}}

\theoremstyle{plain}

\theoremstyle{definition}

\theoremstyle{remark}

\newtheorem{informalProblem}{Informal Problem}

\newcommand{\method}{\textsc{CloudSplat}\xspace}

\newcommand{\methodMV}{{\tt \bf MultiCloudSplat}\xspace}

\newcommand{\methodNaive}{\method$_0$}

\newcommand{\lose}{}
\newcommand{\win}{\cellcolor{green!25}{\checkmark}}

\newcommand{\myrot}[1]{\rotatebox{70}{#1}}

\newcommand{\christos}[1]{}
\newcommand{\boris}[1]{}
\newcommand{\mayank}[1]{}
\newcommand{\amir}[1]{}
\newcommand{\amirraza}[1]{}
\newcommand{\tempHide}[1]{}

\newcommand{\hide}[1]{}

\newcommand{\myTag}[1]{{\bf #1}\xspace}
\newcommand{\gold}{\cellcolor{green!50}}
\newcommand{\goldInText}[1]{\colorbox{green!50}{#1}}
\newcommand{\silver}{\cellcolor{green!25}}
\newcommand{\silverInText}[1]{\colorbox{green!25}{#1}}

\DeclareMathOperator{\CSSI}{CSSI}

\icmltitlerunning{\method: Distributional Contrastive Learning for Tabular Data}

\begin{document}

\twocolumn[
  \icmltitle{\method: Distributional Contrastive Learning for Tabular Data}

  \begin{icmlauthorlist}
    \icmlauthor{Amir Raza}{amzin}
    \icmlauthor{Mayank Jauhari}{amzin}
    \icmlauthor{Vikash Sharma}{amzin}
    \icmlauthor{Vipul Joshi}{amzin}

    \icmlauthor{Boris N Oreshkin}{amzus}
    \icmlauthor{Anurag Tripathi}{amzin}
    \icmlauthor{Christos Faloutsos}{amzus}
  \end{icmlauthorlist}

  \icmlaffiliation{amzin}{Amazon, India}
  \icmlaffiliation{amzus}{Amazon, USA}

  \icmlcorrespondingauthor{Amir Raza}{amirraz@amazon.com}

  \icmlkeywords{two-sample testing, differentiable test statistic, embedding separability, Wasserstein distance, contrastive learning, representation learning}

  \vskip 0.3in
]

\printAffiliationsAndNotice{}

\begin{abstract}
Evaluating whether a learned encoder separates classes well currently requires training a downstream classifier, an expensive, protocol-dependent step that conflates representation quality with classifier choice.
We propose the \method Separability Index (CSSI), a differentiable two-sample test statistic that answers this question directly: it tests whether the distributions of within-class and between-class embedding distances are separable.
CSSI sorts both distance collections and compares them position-by-position via a penalized 1D Wasserstein distance with a generalized $p$-mean: at $p{=}1$ it reduces to a standard average-difference test (analogous to a $t$-statistic on sorted distances), while $p \to \infty$ focuses on the single worst-separated quantile position (the $W_\infty$ distance on sorted distances).
Unlike kNN accuracy or silhouette (which are non-differentiable), CSSI is differentiable, enabling its direct use as a training loss.
We demonstrate this bridge in two roles:
\begin{inparaenum}[(a)]
\item \textbf{As a training loss:} plugging CSSI into a contrastive learning framework (\method) yields state-of-the-art tabular embeddings, winning on 6/7 datasets at 5\% labels against five loss baselines, 7/11 benchmarks against SCARF, and achieving rank 1.9 among six SSL methods, all with a frozen encoder;
\item \textbf{As a probe-free diagnostic:} CSSI achieves Spearman $\rho \in [+0.73, +0.92]$ with linear-probe accuracy across three foundation-model architectures on 19 datasets, correctly identifies separability on non-convex geometries where centroid-based metrics fail, and (unlike all competing diagnostics) can be directly optimized.
\end{inparaenum}
The $p$ parameter provides explicit sensitivity control: low $p$ tests average separation, high $p$ tests worst-case separation, enabling practitioners to tune the test's power profile to their application.

\hide{{\underline{Reproducibility}}: all datasets are publicly available via OpenML.}

\end{abstract}

\section{Introduction}

How should we test whether a learned embedding separates classes?
Standard metrics (kNN accuracy, silhouette score, centroid-based indices) are either non-differentiable or assume convex cluster geometry, making them unsuitable as training objectives.
We propose framing embedding evaluation as a \emph{two-sample test}: given the empirical distributions of within-class (positive) and between-class (negative) pairwise distances, test $H_0$: both distributions are identical against $H_1$: negatives are stochastically larger than positives.\footnote{We evaluate on publicly available datasets from OpenML: \url{https://www.openml.org/}.}

Our test statistic, the \method Separability Index (CSSI), sorts both distance collections and compares them position-by-position via a penalized Wasserstein distance with a generalized $p$-mean.
The key insight is that this statistic is \emph{differentiable with respect to the embeddings}: sorting is piecewise linear, and the softplus margin penalty is smooth.
This enables a direct bridge between \emph{testing} (evaluating embedding quality post hoc) and \emph{optimization} (using the same functional as a contrastive training loss).

The $p$ parameter interpolates between classical test statistics: $p{=}1$ computes the mean signed difference across all quantile positions (analogous to a paired $t$-test on sorted distances); $p \to \infty$ focuses on the single worst-separated quantile position (the $W_\infty$ distance between sorted distributions).
Intermediate $p \in [20, 100]$ provides a practical sweet spot, concentrating gradient on the hardest negatives without the instability of low-temperature InfoNCE (Appendix~\ref{app:collapse_analysis}).

\begin{figure*}[!t]
  \centering
  \includegraphics[width=\textwidth]{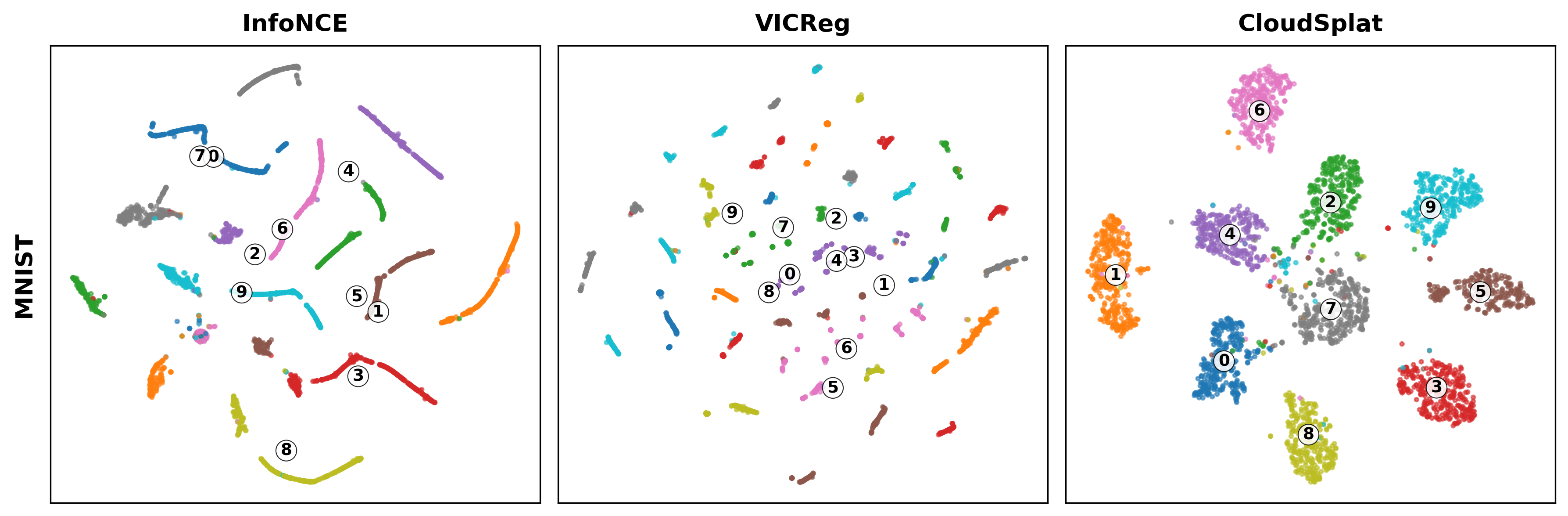}
  \caption{\myTag{\method (rightmost) produces compact, well-separated clusters.} t-SNE on MNIST (10 classes) with class labels: "0",
  "1", \ldots "9".
  Notice that other baselines separate the members of each class to multiple, disconnected  clusters.}
  \label{fig:tsne_main}
\end{figure*}

A fundamental challenge when optimizing any distributional test statistic as a loss is preventing representation collapse \citep{bardes2021vicreg,hollmann2025accurate}: the encoder can trivially maximize separation by mapping all points to a single direction. Existing methods can suffer from such collapse (Figure~\ref{fig:tsne_main}), producing degenerate similarity distributions that render the test statistic meaningless.

\begin{informalProblem} (Differentiable separability testing)
\begin{compactitem}
    \item \textbf{Given} pairwise distance distributions $\mathcal{D}_{\text{pos}}$ (within-class) and $\mathcal{D}_{\text{neg}}$ (between-class) from an embedding $f_\theta : \mathbb{R}^d \to \mathbb{S}^{d_{\text{emb}}-1}$,
    \item \textbf{construct} a test statistic $T(f_\theta)$ that (i) measures whether $\mathcal{D}_{\text{neg}}$ is stochastically larger than $\mathcal{D}_{\text{pos}}$, (ii) is differentiable w.r.t.\ $\theta$, and (iii) provides tunable sensitivity via a power parameter $p$,
    \item \textbf{such that} optimizing $T$ as a training loss produces embeddings that maximize downstream task performance.
\end{compactitem}
\end{informalProblem}

\begin{figure*}[!t]
  \centering
  \begin{minipage}[t]{0.55\textwidth}
    \vspace{0pt}%
    \centering
    \small
    \setlength{\tabcolsep}{3pt}
    \resizebox{\linewidth}{!}{%
    \begin{tabular}{l||cccccc|c}
      \toprule
      \textbf{Property}
      & \myrot{SCARF}
      & \myrot{VIME}
      & \myrot{SubTab}
      & \myrot{PTaRL}
      & \myrot{T-JEPA}
      & \myrot{RaTab}
      & \myrot{\method} \\
      \midrule
      Latent-space augment.      &$\lose$&$\lose$&$\lose$&$\lose$&$\win$ &$\win$ &$\win$ \\
      Collapse regularization     &$\lose$&$\lose$&$\lose$&$\win$ &$\win$ &$\lose$&$\win$ \\
      Hard-negative separation    &$\lose$&$\lose$&$\lose$&$\lose$&$\lose$&$\lose$&$\win$ \\
      Distributional loss        &$\lose$&$\lose$&$\lose$&$\lose$&$\lose$&$\lose$&$\win$ \\
      Multi-augmented views       &$\lose$&$\lose$&$\win$ &$\lose$&$\win$ &$\lose$&$\win$ \\
      Any encoder architecture    &$\win$ &$\win$ &$\lose$&$\win$ &$\lose$&$\lose$&$\win$ \\
      Feat.\ corr.\ preservation &$\lose$&$\lose$&$\lose$&$\lose$&$\lose$&$\win$ &$\win$ \\
      \midrule
      Label-free encoder          &$\win$ &$\win$ &$\win$ &$\lose$&$\win$ &$\win$ &$\win$ \\
      Frozen encoder eval         &$\lose$&$\lose$&$\win$ &$\lose$&$\win$ &$\lose$&$\win$ \\
      \bottomrule
    \end{tabular}%
    }
  \end{minipage}%
  \hfill
  \begin{minipage}[t]{0.42\textwidth}
    \vspace{0pt}%
    \centering
    \includegraphics[width=0.85\linewidth]{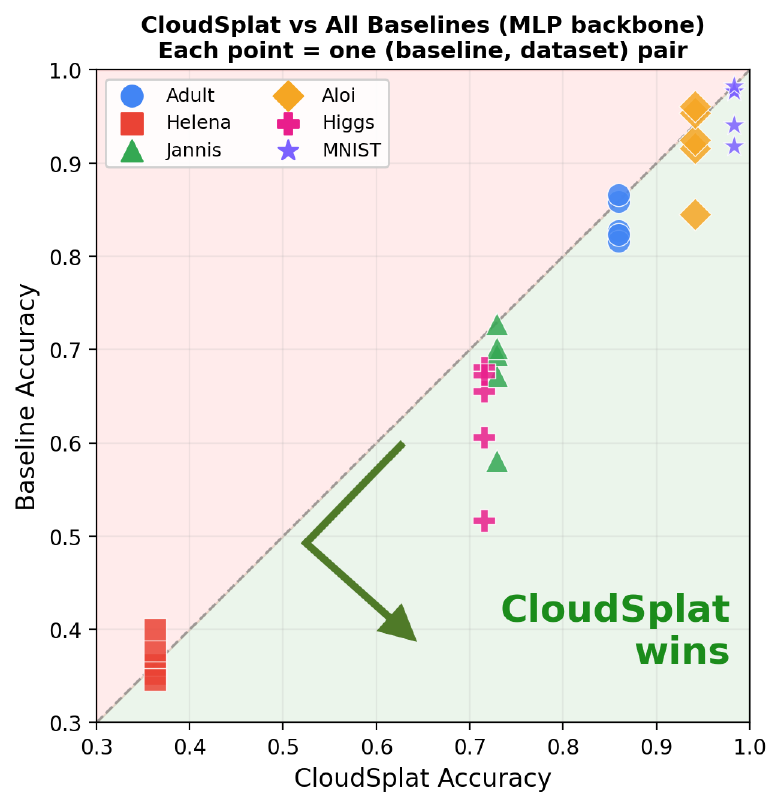}
  \end{minipage}
  \caption{
  \myTag{\method wins on features (left) and accuracy (right).}
  {\em (Left)} Nine design axes; \method is the only method covering all nine. Bottom two rows: ``label-free encoder'' = no labels in encoder training; ``frozen encoder eval'' = encoder not fine-tuned downstream.
  {\em (Right)} Accuracy parity vs.\ SSL baselines (Table~\ref{tab:ssl_comparison}, MLP, frozen encoder, 100\% labels). Each point is one (baseline, dataset) pair; below diagonal = \method wins. California excluded (RMSE metric).}
  \label{fig:design-and-parity}
\end{figure*}

\hide{
\amir{
\begin{compactenum}
    \item How effective is our method?
    \item How good is CSSI as a metric?
    \item How generalizable is our method?
\end{compactenum}
}}
Our contributions span the testing-to-optimization bridge:

\begin{compactenum}

    \item \textbf{A differentiable two-sample test statistic.} CSSI generalizes prior non-differentiable separability indices (DSI/KS) into a smooth, $p$-parameterized functional that admits backpropagation while retaining diagnostic power: Spearman $\rho \in [+0.73, +0.92]$ with downstream accuracy across three foundation models on 19 datasets (Table~\ref{tab:metric-comparison-main}, Appendix~\ref{app:diagnostic-comparison}).

    \item \textbf{From test to loss: contrastive learning via CSSI.} Using CSSI as a training objective yields \method, which wins on several datasets over recent baselines
    (Tables~\ref{tab:loss_comparison},
    \ref{tab:ssl_comparison}, and
    Figure~\ref{fig:design-and-parity} (right)), including 7/11 OpenML-CC18 benchmarks against SCARF (Appendix~\ref{app:scarf_detail}), demonstrating that optimizing a well-designed test statistic directly improves embedding quality.

    \item \textbf{Sensitivity control via $p$.} The generalized-mean power $p$ provides explicit control over the test's sensitivity profile: low $p$ tests average separation, high $p$ tests worst-case separation (Table~\ref{tab:p_ablation_main}). This is agnostic to encoder architecture (MLP, ResNet, Transformer; Section~\ref{section4}), label fraction, and evaluation protocol.
\end{compactenum}

\begin{figure*}[!t]
    \centering
    \includegraphics[width=0.65\textwidth]{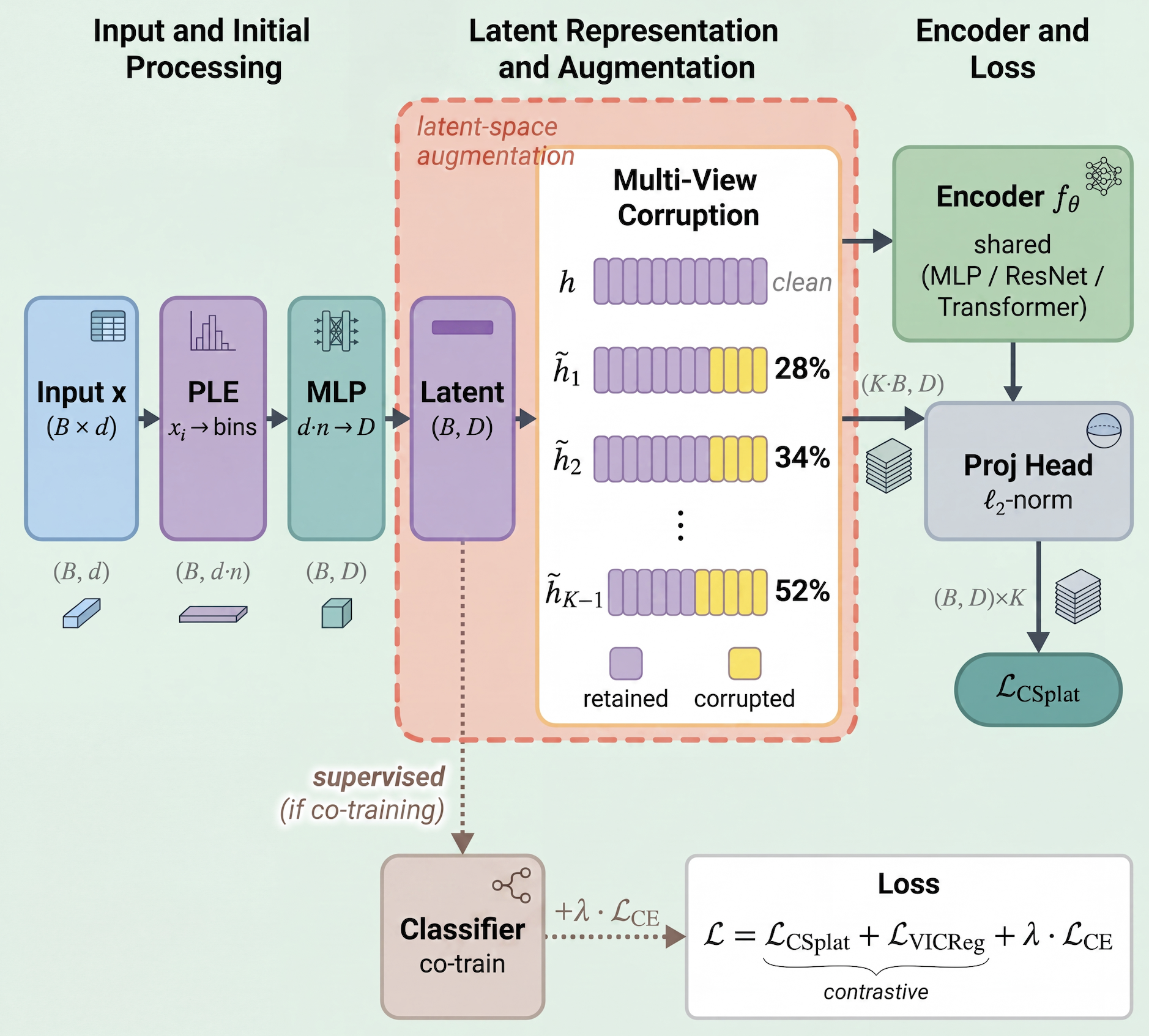}
    \caption{\myTag{\method pipeline:} Heterogeneous tabular input $\mathbf{x}_i$ is encoded through a unified MLP to latent representation $\mathbf{z}$. \method applies selective Gaussian noise in latent space ($\tilde{\mathbf{z}} = \mathbf{z} + \boldsymbol{\epsilon}$) with probability $\rho$. Both original and augmented representations pass through shared encoder and projection head to produce $\ell_2$-normalized embeddings, optimized using either the $\method_\tau$ loss or the \method distributional margin loss with VICReg regularization.}
    \label{fig:lace_architecture}
\end{figure*}
\section{Related Work}\vspace{-2mm}
\label{sec:related-work-new}

Self-supervised learning (SSL) for tabular data must overcome the absence of natural augmentations that drive success in vision and language~\citep{borisov2022deep}. Only \method fulfills
all specifications of Figure~\ref{fig:design-and-parity}; we organize related work into two groups.
\paragraph{Augmentation strategies.}
The dominant input-space approach corrupts raw features to form positive pairs: SCARF~\citep{bahri2021scarf} replaces features with marginal samples, VIME~\citep{yoon2020vime} adds mask estimation, and SubTab~\citep{ucar2021subtab} uses random feature subsets. All input-space methods corrupt without regard to the data manifold~\citep{goyal2020drocc}, risking out-of-distribution samples or trivial shortcuts from intact correlated features.
In representation space, RaTab~\citep{eo2025representation} augments via truncated SVD but the perturbation is static; SwitchTab~\citep{wu2024switchtab}, BinRecon~\citep{lee2024b}, and T-JEPA~\citep{thimonier2024tjepa} use reconstruction or masked-prediction pretext tasks rather than contrastive objectives.
\method differs by performing \emph{learned} Gaussian perturbations in latent space with \emph{varying} corruption rates across $K$ views\hide{, generating a rich positive-pair distribution that spans easy to hard pairs for effective distributional comparison}.
\paragraph{Loss objectives and distributional separation.}
The InfoNCE loss~\citep{oord2018representation} mediates alignment and uniformity through a single temperature $\tau$~\citep{wang2020understanding}; low $\tau$ focuses on hard negatives but risks instability~\citep{chuang2020debiased}, while high $\tau$ yields uninformative gradients. Dynamic schedules~\citep{kukleva2023temperature} and collapse-prevention regularizers such as VICReg~\citep{bardes2021vicreg} have been explored, but primarily in vision.
\hide{\method introduces two departures: (1) decoupled temperatures $\tau_{\text{num}}$ and $\tau_{\text{denom}}$ for independent control of positive alignment and hard-negative emphasis, and (2) the \method distributional margin loss that replaces temperature-based control entirely.}
The Distributional Separation Index (DSI)~\citep{guan2020dsi,guan2021dsi} measures class separability by comparing distance distributions using the non-differentiable KS statistic. Optimal transport (OT) has been connected to contrastive learning~\citep{shi2023understanding,chen2024contrastive_ot}, but existing work uses OT to model couplings between samples, not to compare distributions of positive vs.\ negative distances.
Recent work learns deep kernels to maximize MMD test power~\citep{liu2020deep_kernel}, but the learned representations serve the test alone, not downstream tasks. \method inverts this: we use a kernel-free Wasserstein-based test statistic directly as a self-supervised loss, producing representations for downstream classification while eliminating kernel selection and providing explicit sensitivity control via $p$.

\section{Method}\vspace{-2mm}
\label{section3}

\subsection{Problem Setting and Architecture}

Let $\mathcal{X} = \{x_i\}_{i=1}^N$ be a tabular dataset with $n_d$ numerical and $n_c$ categorical features.
We learn an embedding function $f_\theta : \mathbb{R}^d \to \mathbb{S}^{d_{\text{emb}}-1}$ via self-supervised contrastive pretraining, then freeze the encoder and train a downstream classifier on the fixed embeddings (Figure~\ref{fig:lace_architecture}).

\paragraph{Feature encoding + latent augmentation.}
Numerical features are encoded via PLE (Piecewise Linear Encoding) and mapped to a latent space $\mathbf{h} \in \mathbb{R}^{D}$ by a projection MLP.
Unlike methods that corrupt raw input features, \method augments in this learned latent space:
\begin{equation}
\tilde{\mathbf{h}} = \mathbf{h} + \boldsymbol{\epsilon}, \quad
\epsilon_j \sim
\begin{cases}
\mathcal{N}(0, \eta^2) & \text{w.p. } \rho, \\
0 & \text{w.p. } 1 - \rho,
\end{cases}
\label{eq:latent_augmentation}
\end{equation}
creating positive pairs $(\mathbf{h}, \tilde{\mathbf{h}})$ that stay close to the data manifold (Algorithm~\ref{alg:cloudsplat}, Step~1).

\paragraph{Encoder backbone $f_\theta$.}
Any differentiable architecture (MLP, ResNet, Transformer) can serve as the encoder backbone.
A projection head $g_\phi$ maps encoder outputs to $\ell_2$-normalized embeddings on $\mathbb{S}^{D'-1}$.


\paragraph{From temperature schedules to distributional separation.}
\label{sec:dsi_motivation}

The standard InfoNCE loss (Section~\ref{sec:related-work-new}) for a batch of $B$ samples is:
\begin{equation}
    \mathcal{L}_{\text{InfoNCE}} = -\frac{1}{B}\sum_{i=1}^{B} \log \frac{\exp(s_{i,i}/\tau)}{\sum_{k=1}^{B}\exp(s_{i,k}/\tau)},
    \label{eq:infonce}
\end{equation}
where $s_{i,j}$ is the cosine similarity between embeddings and $\tau > 0$ controls the alignment-uniformity tradeoff (Section~\ref{sec:related-work-new}).

\paragraph{$\method_\tau$: decoupled temperature as a first step.}
We decouple InfoNCE into separate temperatures for the positive pair ($\tau_{\text{num}}$) and negatives ($\tau_{\text{denom}}$):
\begin{equation}
    \mathcal{L}_{\text{decoupled}} = -\frac{1}{B}\sum_{i=1}^{B} \log \frac{\exp(s_{i,i}/\tau_{\text{num}})}{\sum_{k=1}^{B}\exp(s_{i,k}/\tau_{\text{denom}})},
    \label{eq:decoupled_infonce}
\end{equation}
equivalent to the concentration parameter $\beta = 1/\tau_{\text{denom}}$ discussed in Section~\ref{sec:related-work-new}.
We anneal $\tau_{\text{denom}}$ from $1.0$ to a terminal value in $[0.05, 0.1]$ (selected per dataset by Optuna) during training.
This improves over vanilla InfoNCE (Table~\ref{tab:loss_comparison}), but requires a hand-designed schedule and the $\log$-sum-exp still collapses the negative distribution into a single scalar.
Moreover, without VICReg regularization, small $\tau_{\text{denom}}$ concentrates gradients on a few hard negatives, allowing the encoder to satisfy the loss with a rank-1 projection, producing dimensional collapse.

\paragraph{The \method loss: distributional margin via sorted comparison.}
Rather than tuning temperature schedules, we directly compare the \emph{distributions} of positive and negative pairwise distances, sidestepping the retrieval-versus-clustering trade-off where no single $\tau$ is optimal across tasks.
We construct two point clouds on the real line: $\mathcal{D}_{\text{pos}}$ (within-sample distances) and $\mathcal{D}_{\text{neg}}$ (between-sample distances), sort both, and compare position by position.
The penalty at each position $k$ is zero when the negative is sufficiently farther than the positive, and positive otherwise:
\begin{equation}
    \mathcal{L}_{\text{CSplat}} = \left(\frac{1}{N_{\text{pairs}}}\sum_{k=1}^{N_{\text{pairs}}} \bigl[\max(0,\; d^{+}_{(k)} - d^{-}_{(k)} + m)\bigr]^{p}\right)^{\!1/p},
    \label{eq:dsi_loss}
\end{equation}
where $d^{+}_{(k)}$ and $d^{-}_{(k)}$ are the $k$-th smallest positive and negative distances (sorted ascending), $N_{\text{pairs}}$ is the matched cardinality after subsampling ($B$ for single-view, $\binom{K}{2}B$ for multi-view), $m > 0$ is the margin, and $p \geq 1$ controls the generalized mean.
In practice, we replace $\max(0,\cdot)$ with $\text{softplus}(x) = \log(1+e^x)$, which provides gradient for all finite inputs rather than zeroing out once the margin is satisfied.

This extends the Distributional Separation Index (DSI~\citep{guan2020dsi,guan2021dsi}, Section~\ref{sec:related-work-new}), which compares distance distributions using the non-differentiable Kolmogorov-Smirnov statistic as a supervised evaluation metric. Our differentiable variant, the CloudSplat Separability Index (CSSI), replaces the KS statistic with a 1D Wasserstein formulation: at $p{=}1$ and $m{=}0$ it reduces to the signed $W_1$ gap between sorted distances (a Wasserstein analogue of DSI), and as $p \to \infty$ it focuses on the single worst-separated quantile position ($W_\infty$).
We make three changes: (a) replace class labels with view correspondence (self-supervised), (b) replace KS with the 1D Wasserstein distance (differentiable), and (c) add a directional margin penalty.
For equal-size empirical distributions, 1D Wasserstein admits a closed form: sort both sets and compare position-by-position (Algorithm~\ref{alg:cloudsplat}, Step~4).
While KS captures only the single point of maximum divergence, the Wasserstein formulation with $p{=}1$ penalizes all positions equally and higher $p$ concentrates on the worst-separated positions.

\paragraph{Two departures from standard losses.}
\begin{compactenum}
    \item \textbf{Distributions, not individual pairs.} Triplet loss compares one $(d^+, d^-)$ pair per anchor; InfoNCE collapses all negatives into one scalar. \method compares full sorted distributions, providing gradient to every pair.
    \item \textbf{Generalized $p$-mean.} $p{=}1$ averages penalties; $p{=}2$ upweights the worst-separated positions; $p{\to}\infty$ focuses on the single worst position. Empirically, accuracy improves sharply from $p{=}1$ to $p{=}20$ and plateaus at $p \in [20, 100]$, with slight decline at $p{=}200$ (Appendix~\ref{app:p_ablation}).
\end{compactenum}

\begin{figure*}[t]
    \centering
    \includegraphics[width=\textwidth]{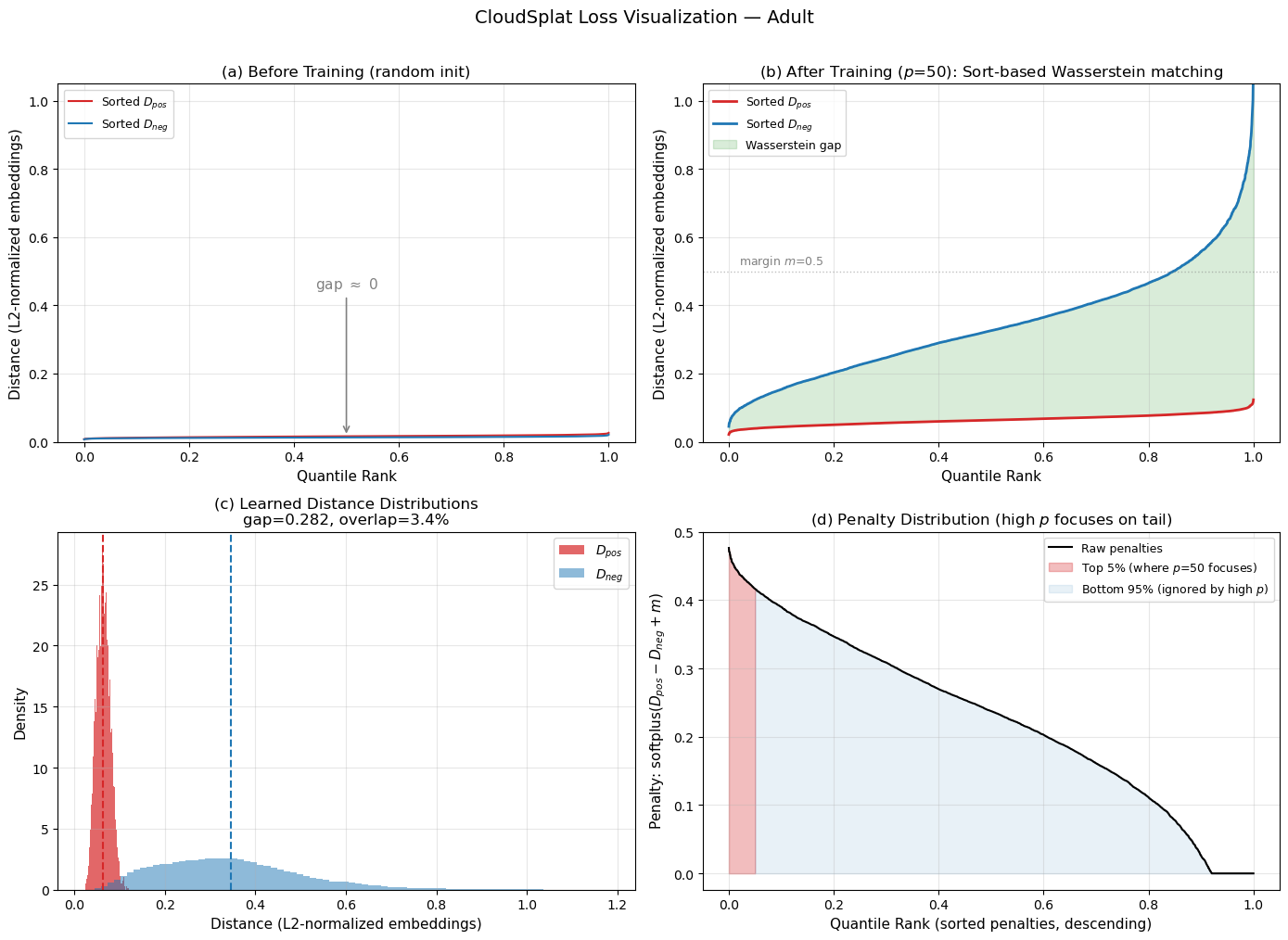}
    \caption{\myTag{\method loss mechanism on Adult ($p{=}50$).}
    (a) Before training: sorted positive and negative distances are indistinguishable (gap $\approx 0$).
    (b) After training: sort-based Wasserstein matching (Eq.~\ref{eq:dsi_loss}) produces separation across all quantile ranks; the dashed line shows margin $m{=}0.5$.
    (c) Learned distance distributions: 3.4\% overlap, mean gap $= 0.282$ (margin satisfied at upper quantiles where $d^- - d^+ > m$).
    (d) Penalty distribution (sorted descending): high $p$ concentrates gradient on the top 5\% of hardest violations (pink), leaving the satisfied 95\% with near-zero gradient.}
    \label{fig:loss_visualization}
\end{figure*}

To prevent collapse, we add VICReg regularization (Section~\ref{sec:related-work-new}):
\begin{equation}
    \mathcal{L}_{\text{total}} = \mathcal{L}_{\text{CSplat}} + \lambda_{\text{var}} \cdot \mathcal{L}_{\text{var}} + \lambda_{\text{cov}} \cdot \mathcal{L}_{\text{cov}}.
    \label{eq:csplat_total}
\end{equation}

\begin{algorithm}[t]
\caption{\methodNaive: Single-View Distributional Margin Loss}
\label{alg:cloudsplat}
\begin{algorithmic}[1]
\REQUIRE Batch $\{x_i\}_{i=1}^{B}$; corruption rate $\rho$; noise scale $\eta$; margin $m$; power $p$
\ENSURE Scalar loss $\mathcal{L}_{\text{total}}$

\STATE \textbf{// Step 1: Project to latent space, create corrupted view}
\STATE $\mathbf{h}_i \leftarrow \text{MLP}(x_i)$; \quad $\tilde{\mathbf{h}}_i \leftarrow \mathbf{h}_i + \text{Bernoulli}(\rho) \odot \mathcal{N}(0, \eta^2)$ \hfill $\forall\, i$
\STATE \textbf{// Step 2: Encode + $\ell_2$-normalize both views (shared weights)}
\STATE $\hat{\mathbf{z}}_i^{(0)} \leftarrow \text{Encode}(\mathbf{h}_i)$; \quad $\hat{\mathbf{z}}_i^{(1)} \leftarrow \text{Encode}(\tilde{\mathbf{h}}_i)$ \hfill $\forall\, i$
\STATE \textbf{// Step 3: Pairwise squared distances}
\STATE $d^+_i \leftarrow \|\hat{\mathbf{z}}_i^{(0)} - \hat{\mathbf{z}}_i^{(1)}\|^2$ \hfill $\triangleright$ \textit{$B$ within-sample (positive) distances}
\STATE $d^-_{ij} \leftarrow \|\hat{\mathbf{z}}_i^{(0)} - \hat{\mathbf{z}}_j^{(1)}\|^2,\; i {\neq} j$ \hfill $\triangleright$ \textit{Between-sample (negative) distances}
\STATE Subsample $B$ negatives uniformly to match $|\{d^+\}|$ \hfill $\triangleright$ \textit{Equal sizes for exact 1D Wasserstein}
\STATE \textbf{// Step 4: Sort both, compare position by position (core of \method)}
\STATE $\mathbf{d}^+ \leftarrow \text{Sort}(\{d^+_i\})$; \quad $\mathbf{d}^- \leftarrow \text{Sort}(\text{subsampled negatives})$
\STATE $\mathcal{L}_{\text{CSplat}} \leftarrow \left( \frac{1}{B} \sum_{k=1}^{B} \bigl[\text{softplus}(d^+_k - d^-_k + m)\bigr]^p \right)^{1/p}$
\STATE \textbf{// Step 5: VICReg on encoder outputs before $\ell_2$-normalization (Eq.~\ref{eq:csplat_total})}
\STATE $\mathcal{L}_{\text{total}} \leftarrow \mathcal{L}_{\text{CSplat}} + \lambda_{\text{var}} \cdot \mathcal{L}_{\text{var}} + \lambda_{\text{cov}} \cdot \mathcal{L}_{\text{cov}}$
\RETURN $\mathcal{L}_{\text{total}}$
\end{algorithmic}
\end{algorithm}
\hide{\noindent where $\text{Encode}(\cdot) = g_\phi(f_\theta(\cdot)) / \|g_\phi(f_\theta(\cdot))\|_2$ denotes the shared encoder + projection + $\ell_2$-normalization.}

\subsection{Multi-View Extension (\methodMV)}
\label{sec:multiview}

The single-view setting produces only $B$ positive distances but $B(B{-}1)$ negatives, undersampling the positive distribution.
\methodMV generates $K$ views per sample at linearly spaced corruption rates, yielding $\binom{K}{2} \cdot B$ positive distances that span easy-to-hard pairs.
Negatives are computed from a single view pair (cost scales linearly with $K$).
The full procedure is in Algorithm~\ref{alg:multi-cloudsplat} (Appendix).

\paragraph{Variant summary.}
We denote the single-view distributional margin loss as \methodNaive (Algorithm~\ref{alg:cloudsplat}), its multi-view extension as \method (Algorithm~\ref{alg:multi-cloudsplat}, Appendix), and the variant that adds a supervised cross-entropy term ($\lambda \cdot \mathcal{L}_{\text{CE}}$) on labeled data during pretraining as $\method_{\text{cotrain}}$.

\paragraph{Curriculum scheduling.}
Both variants benefit from progressive training: $\method_\tau$ anneals temperature and corruption jointly, while the \method loss anneals corruption rate alone (coarse-to-fine).


\begin{table}[t]
\centering
\small
\setlength{\tabcolsep}{4pt}
\caption{\myTag{CSSI as a diagnostic:} Spearman $\rho$(metric, LP accuracy) across $n=19$
datasets for three tabular FM configurations. CSSI achieves strong
rank correlation ($\rho \in [+0.73, +0.92]$) while
being the only metric that is differentiable and admits explicit
sensitivity control via $p$.}
\label{tab:metric-comparison-main}
\begin{tabular}{@{}lcccc@{}}
\toprule
Signal & \rotatebox{70}{TabPFN-solo} & \rotatebox{70}{TabPFN-ens} & \rotatebox{70}{TabICL} & \rotatebox{70}{ICL-mean} \\
\midrule
$\CSSI_1$ (ours)   & 0.92 & 0.91 & 0.73 & 0.83 \\
kNN-10 acc.        & 0.89 & \textbf{0.97} & \textbf{0.95} & \textbf{0.94} \\
Silhouette         & \textbf{0.95} & 0.96 & 0.88 & 0.93 \\
$-$Davies-Bouldin  & 0.91 & 0.93 & 0.83 & 0.91 \\
Calinski-Harab.    & 0.79 & 0.85 & 0.70 & 0.75 \\
\bottomrule
\end{tabular}
\end{table}

\begin{figure}[t]
  \centering
  \includegraphics[width=\columnwidth]{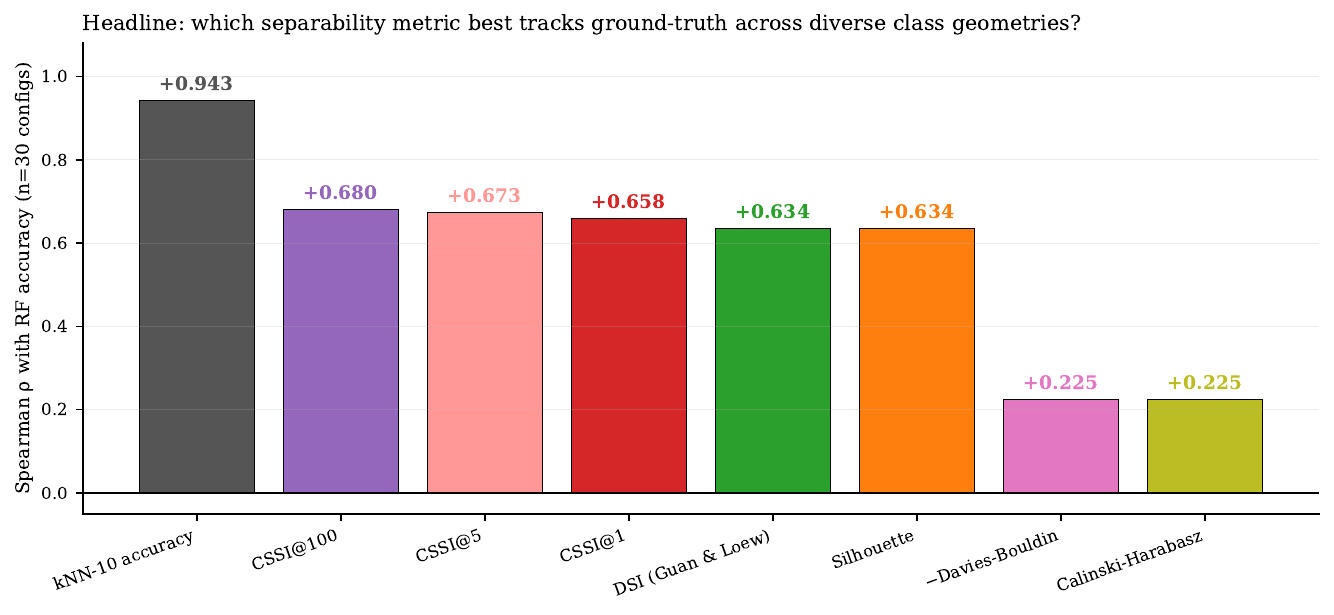}
  \caption{\myTag{Which separability metric best tracks ground truth?} Spearman
  $\rho$(metric, RF accuracy) across 30 (shape, noise) configurations.
  Centroid-based metrics (Davies-Bouldin, Calinski-Harabasz) fail on
  non-convex shapes ($\rho \approx 0.22$). CSSI maintains $\rho \approx 0.67$
  while being the only differentiable option among the
  distance-distribution metrics.}
  \label{fig:shape-noise-main}
\end{figure}


\begin{table*}[t]
\centering
\caption{\myTag{\method wins on loss ablation:} All five losses use the same MLP+PLE architecture and hyperparameter budget (150 Optuna trials).
Downstream: linear probe on frozen embeddings.
\goldInText{Best} and \silverInText{2nd best} per column.
California uses RMSE ($\downarrow$); all others use accuracy ($\uparrow$).}
\label{tab:loss_comparison}
\small

\vspace{0.5em}
\textbf{(a) Label fraction = 0.05 (5\% labeled data)}
\vspace{0.3em}

\resizebox{\textwidth}{!}{
\begin{tabular}{l ccccccc c}
\toprule
\textbf{Loss} & \textbf{Helena} & \textbf{Jannis} & \textbf{Adult} & \textbf{Higgs} & \textbf{Aloi} & \textbf{MNIST} & \textbf{Calif.}$\downarrow$ & \textbf{Avg Rank} \\
\midrule
\multicolumn{9}{l}{\textit{Baselines}} \\
Vanilla InfoNCE
  & $27.37$\tiny{$\pm$0.26}
  & \silver $73.34$\tiny{$\pm$0.27}
  & $83.46$\tiny{$\pm$0.56}
  & $67.67$\tiny{$\pm$1.09}
  & $65.46$\tiny{$\pm$0.40}
  & $89.57$\tiny{$\pm$3.17}
  & \silver $0.491$\tiny{$\pm$.011}
  & 3.43 \\
VICReg
  & $26.29$\tiny{$\pm$0.55}
  & $71.85$\tiny{$\pm$0.75}
  & \silver $84.15$\tiny{$\pm$0.61}
  & $64.37$\tiny{$\pm$2.47}
  & \gold $70.89$\tiny{$\pm$0.68}
  & $93.49$\tiny{$\pm$0.80}
  & $0.520$\tiny{$\pm$.014}
  & 3.57 \\
\midrule
\multicolumn{9}{l}{\textit{Our proposed methods}} \\
$\method_\tau$
  & \silver $27.49$\tiny{$\pm$0.26}
  & \gold $73.50$\tiny{$\pm$0.22}
  & $72.50$\tiny{$\pm$24.6}
  & \silver $68.85$\tiny{$\pm$0.24}
  & \silver $70.85$\tiny{$\pm$0.56}
  & \silver $93.69$\tiny{$\pm$0.29}
  & $0.497$\tiny{$\pm$.009}
  & \gold $2.43$ \\
\methodNaive
  & $27.44$\tiny{$\pm$0.19}
  & $68.69$\tiny{$\pm$4.48}
  & \gold $84.87$\tiny{$\pm$0.20}
  & $66.19$\tiny{$\pm$1.60}
  & $67.54$\tiny{$\pm$0.55}
  & \gold $93.92$\tiny{$\pm$0.32}
  & $0.502$\tiny{$\pm$.009}
  & 3.00 \\
\method
  & \gold $28.47$\tiny{$\pm$0.32}
  & $72.84$\tiny{$\pm$0.33}
  & $82.85$\tiny{$\pm$0.61}
  & \gold $68.98$\tiny{$\pm$0.32}
  & $67.06$\tiny{$\pm$0.64}
  & $92.76$\tiny{$\pm$0.49}
  & \gold $0.490$\tiny{$\pm$.011}
  & \silver $2.57$ \\
\midrule
\multicolumn{8}{r}{\textit{Proposed methods win:}} & \textbf{6/7} \\
\bottomrule
\end{tabular}}

\vspace{1.2em}

\textbf{(b) Label fraction = 1.0 (100\% labeled data)}
\vspace{0.3em}

\resizebox{\textwidth}{!}{
\begin{tabular}{l ccccccc c}
\toprule
\textbf{Loss} & \textbf{Helena} & \textbf{Jannis} & \textbf{Adult} & \textbf{Higgs} & \textbf{Aloi} & \textbf{MNIST} & \textbf{Calif.}$\downarrow$ & \textbf{Avg Rank} \\
\midrule
\multicolumn{9}{l}{\textit{Baselines}} \\
Vanilla InfoNCE
  & \silver $36.25$\tiny{$\pm$0.27}
  & \gold $77.61$\tiny{$\pm$0.33}
  & $85.85$\tiny{$\pm$0.34}
  & $77.01$\tiny{$\pm$0.31}
  & $93.18$\tiny{$\pm$0.15}
  & $96.39$\tiny{$\pm$3.85}
  & $0.395$\tiny{$\pm$.009}
  & 3.36 \\
VICReg
  & $34.71$\tiny{$\pm$0.15}
  & $75.03$\tiny{$\pm$2.57}
  & $85.76$\tiny{$\pm$0.35}
  & $77.01$\tiny{$\pm$0.88}
  & $94.84$\tiny{$\pm$0.18}
  & \gold $98.42$\tiny{$\pm$0.11}
  & $0.405$\tiny{$\pm$.010}
  & 3.93 \\
\midrule
\multicolumn{9}{l}{\textit{Our proposed methods}} \\
$\method_\tau$
  & $35.95$\tiny{$\pm$0.12}
  & $76.42$\tiny{$\pm$0.79}
  & $85.42$\tiny{$\pm$0.70}
  & $77.50$\tiny{$\pm$0.27}
  & \gold $95.99$\tiny{$\pm$0.18}
  & $98.37$\tiny{$\pm$0.12}
  & \silver $0.390$\tiny{$\pm$.008}
  & 3.14 \\
\methodNaive
  & $36.05$\tiny{$\pm$0.26}
  & \silver $77.09$\tiny{$\pm$0.29}
  & \gold $85.91$\tiny{$\pm$0.19}
  & \gold $77.85$\tiny{$\pm$0.15}
  & \silver $95.68$\tiny{$\pm$0.13}
  & \silver $98.38$\tiny{$\pm$0.17}
  & \gold $0.389$\tiny{$\pm$.007}
  & \gold $1.71$ \\
\method
  & \gold $36.44$\tiny{$\pm$0.44}
  & $77.00$\tiny{$\pm$0.32}
  & \silver $85.89$\tiny{$\pm$0.16}
  & \silver $77.72$\tiny{$\pm$0.35}
  & ---
  & $98.03$\tiny{$\pm$0.05}
  & $0.391$\tiny{$\pm$.007}
  & \silver $2.50$ \\
\midrule
\multicolumn{8}{r}{\textit{Proposed methods win:}} & \textbf{5/7} \\
\bottomrule
\end{tabular}}

\vspace{0.5em}
{\footnotesize
$\method_\tau$ = InfoNCE with asymmetric $\tau_\text{num} \neq \tau_\text{denom}$;
Vanilla InfoNCE = standard InfoNCE with single $\tau$.}

\end{table*}


\begin{table*}[t]
\centering
\caption{\myTag{\method gets most consistent results and best avg ranks} SSL methods with MLP and ResNet downstream models.
\method uses frozen encoder $+$ deep downstream model with Bayesian hyperparameter optimization.
\goldInText{Best} and \silverInText{2nd best} per downstream choice.
Gray rows use labeled data during pretraining or fine-tune end-to-end.
$\method_{\text{cotrain}}$ achieves the best overall rank ($1.9$), outperforming all baselines including XGBoost and CatBoost.}
\label{tab:ssl_comparison}
\small
\resizebox{\textwidth}{!}{
\begin{tabular}{lcccccccc}
\toprule
& AD $\uparrow$ & HE $\uparrow$ & JA $\uparrow$ & AL $\uparrow$ & CA $\downarrow$ & HI $\uparrow$ & MNIST $\uparrow$ & Avg Rank $\downarrow$ \\
\midrule
\multicolumn{9}{l}{\textit{MLP downstream model}} \\
No pretrain & 0.827 {\scriptsize ±1e-3} & 0.353 {\scriptsize ±1e-3} & 0.672 {\scriptsize ±1e-3} & 0.916 {\scriptsize ±4e-3} & 0.511 {\scriptsize ±3e-3} & \silver 0.681 {\scriptsize ±4e-3} & 0.978 {\scriptsize ±2e-3} & 4.1 \\
+VIME & \silver 0.859 {\scriptsize ±3e-3} & 0.362 {\scriptsize ±6e-3} & 0.695 {\scriptsize ±5e-3} & 0.925 {\scriptsize ±5e-3} & 0.505 {\scriptsize ±4e-2} & 0.655 {\scriptsize ±6e-3} & 0.941 {\scriptsize ±2e-3} & 3.9 \\
+BinRecon & 0.816 {\scriptsize ±8e-3} & 0.346 {\scriptsize ±2e-2} & 0.581 {\scriptsize ±8e-2} & 0.845 {\scriptsize ±5e-2} & 0.498 {\scriptsize ±1e-2} & 0.606 {\scriptsize ±8e-2} & 0.918 {\scriptsize ±5e-2} & 5.4 \\
+SubTab & 0.823 {\scriptsize ±3e-3} & \silver 0.378 {\scriptsize ±2e-3} & 0.702 {\scriptsize ±1e-3} & \silver 0.954 {\scriptsize ±2e-3} & 0.519 {\scriptsize ±3e-2} & 0.673 {\scriptsize ±2e-3} & 0.977 {\scriptsize ±2e-3} & 3.6 \\
+T-JEPA & \gold 0.866 {\scriptsize ±2e-3} & \gold 0.400 {\scriptsize ±4e-3} & \silver 0.728 {\scriptsize ±3e-3} & \gold 0.961 {\scriptsize ±6e-3} & \silver 0.468 {\scriptsize ±4e-2} & 0.517 {\scriptsize ±8e-2} & \gold 0.983 {\scriptsize ±1e-3} & \silver 2.1 \\
\midrule
\multicolumn{9}{l}{\textit{MLP downstream model + \method (ours)}} \\
+\method & \silver 0.859 {\scriptsize ±4e-3} & 0.363 {\scriptsize ±6e-3} & \gold 0.729 {\scriptsize ±4e-3} & 0.941 {\scriptsize ±4e-3} & \gold 0.447 {\scriptsize ±6e-3} & \gold 0.715 & \gold 0.983 & \gold 1.9 \\

\midrule
\multicolumn{9}{l}{\textit{ResNet downstream model}} \\
No pretrain & 0.814 {\scriptsize ±7e-3} & 0.351 {\scriptsize ±2e-3} & 0.666 {\scriptsize ±3e-3} & 0.919 {\scriptsize ±2e-3} & 0.534 {\scriptsize ±2e-3} & 0.674 {\scriptsize ±4e-3} & 0.979 {\scriptsize ±1e-3} & 5.6 \\
+VIME & 0.851 {\scriptsize ±1e-3} & \silver 0.372 {\scriptsize ±2e-3} & 0.699 {\scriptsize ±3e-3} & \silver 0.959 {\scriptsize ±1e-3} & 0.505 {\scriptsize ±1e-2} & 0.688 {\scriptsize ±3e-3} & 0.933 {\scriptsize ±1e-3} & 3.8 \\
+BinRecon & 0.828 {\scriptsize ±9e-3} & 0.327 {\scriptsize ±1e-2} & 0.699 {\scriptsize ±3e-3} & 0.944 {\scriptsize ±1e-3} & 0.471 {\scriptsize ±1e-2} & \silver 0.711 {\scriptsize ±3e-3} & 0.981 {\scriptsize ±2e-3} & 3.8 \\
+SubTab & 0.823 {\scriptsize ±3e-3} & 0.365 {\scriptsize ±3e-3} & 0.702 {\scriptsize ±1e-3} & 0.958 {\scriptsize ±1e-3} & 0.487 {\scriptsize ±2e-2} & 0.675 {\scriptsize ±3e-3} & \gold 0.984 {\scriptsize ±6e-4} & 3.6 \\
+T-JEPA & \gold 0.865 {\scriptsize ±3e-3} & \gold 0.401 {\scriptsize ±2e-3} & \silver 0.718 {\scriptsize ±3e-3} & \gold 0.964 {\scriptsize ±1e-3} & \silver 0.441 {\scriptsize ±8e-2} & 0.705 {\scriptsize ±5e-3} & \silver 0.983 {\scriptsize ±2e-3} & \gold 1.7 \\
\midrule
\multicolumn{9}{l}{\textit{ResNet downstream model + \method (ours)}} \\
+\method & \silver 0.858 & 0.382 & \gold 0.730 & 0.954 {\scriptsize ±5e-4} & \gold 0.427 {\scriptsize ±1e-3} & \gold 0.732 & 0.979 & \silver 2.5 \\
\midrule
\multicolumn{9}{l}{\textit{Labels used throughout}} \\
\rowcolor{gray!15} +PTaRL (MLP) & 0.868 {\scriptsize ±4e-3} & 0.383 {\scriptsize ±2e-3} & 0.710 {\scriptsize ±4e-3} & 0.917 {\scriptsize ±3e-3} & 0.489 {\scriptsize ±2e-3} & 0.713 {\scriptsize ±2e-3} & 0.977 {\scriptsize ±1e-3} & 4.3 \\
\rowcolor{gray!15} +SwitchTab (MLP) & 0.867 {\scriptsize ±N/A} & \gold 0.387 {\scriptsize ±N/A} & 0.726 {\scriptsize ±N/A} & 0.942 {\scriptsize ±N/A} & 0.452 {\scriptsize ±N/A} & 0.724 {\scriptsize ±N/A} & N/A & 3.3 \\
\rowcolor{gray!15} +PTaRL (ResNet) & 0.862 {\scriptsize ±5e-3} & 0.383 {\scriptsize ±2e-3} & 0.723 {\scriptsize ±5e-3} & 0.895 {\scriptsize ±1e-3} & 0.498 {\scriptsize ±1e-3} & 0.713 {\scriptsize ±2e-3} & 0.973 {\scriptsize ±1e-3} & 4.9 \\
\rowcolor{gray!15} XGBoost & 0.872 {\scriptsize ±5e-4} & 0.375 {\scriptsize ±1e-3} & 0.721 {\scriptsize ±1e-3} & 0.951 {\scriptsize ±1e-3} & 0.433 {\scriptsize ±2e-3} & 0.729 {\scriptsize ±1e-3} & 0.980 {\scriptsize ±1e-3} & 3.0 \\
\rowcolor{gray!15} CatBoost & \gold 0.873 {\scriptsize ±1e-3} & 0.381 {\scriptsize ±1e-3} & 0.721 {\scriptsize ±1e-3} & 0.946 {\scriptsize ±9e-4} & 0.430 {\scriptsize ±7e-4} & 0.726 {\scriptsize ±8e-4} & 0.972 {\scriptsize ±3e-3} & 3.3 \\
\rowcolor{gray!15} +$\method_{\text{cotrain}}$ (ours) & 0.870 & 0.374 {\scriptsize ±2e-3} & \gold 0.788 {\scriptsize ±3e-3} & \gold 0.961 & \gold 0.402 {\scriptsize ±8e-3} & \gold 0.820 {\scriptsize ±2e-2} & \gold 0.984 & \gold 1.9 \\

\bottomrule
\end{tabular}}

\vspace{0.3em}
{\footnotesize
AD=Adult, HE=Helena, JA=Jannis, AL=Aloi, CA=California (RMSE), HI=Higgs. Where $\pm$ is omitted, result reflects a single seed.}
\end{table*}

\begin{figure}[t]
    \centering
    \includegraphics[width=\columnwidth]{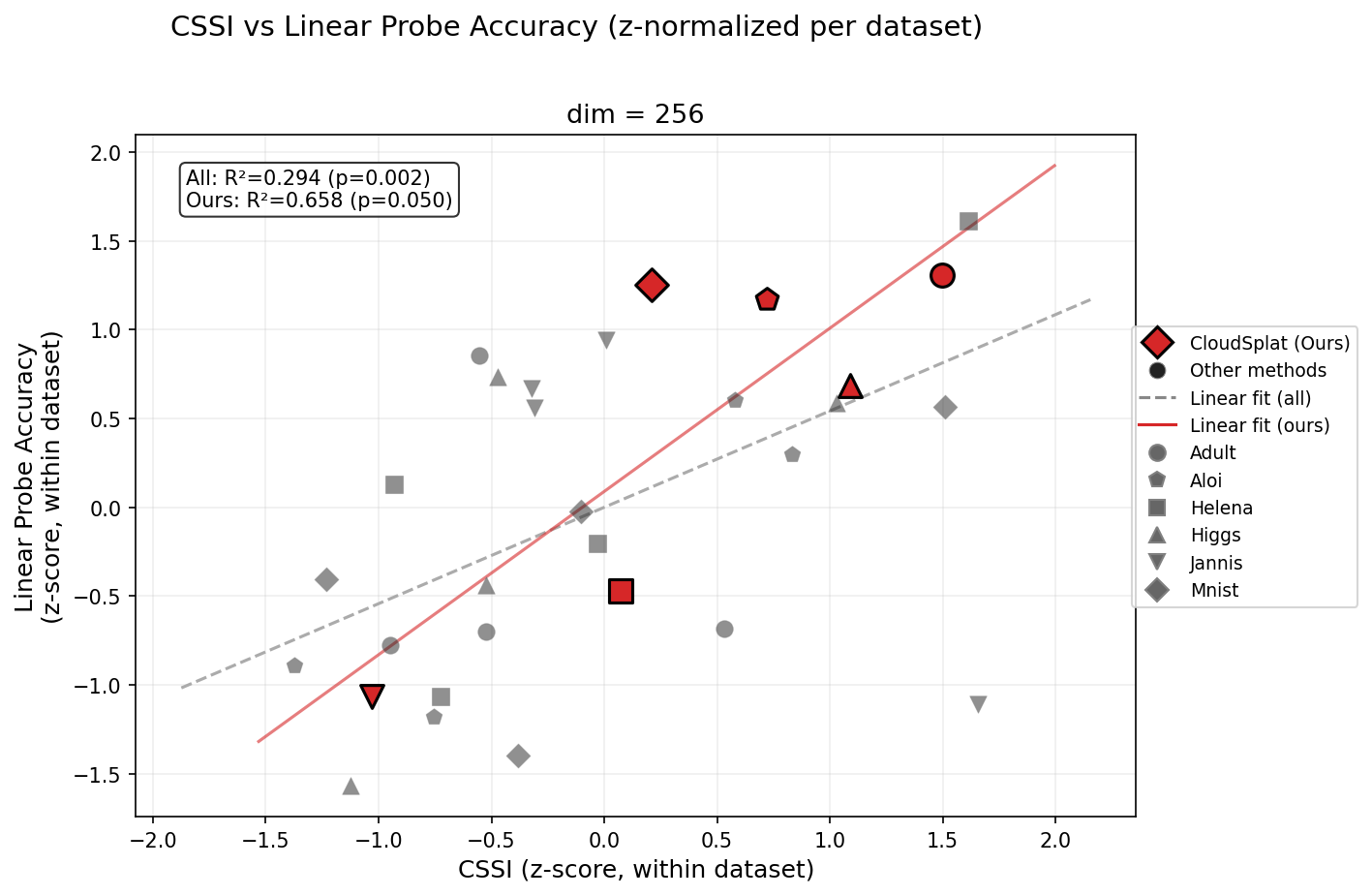}
    \caption{\myTag{CSSI as diagnostic:}
    \method separability index
    (CSSI) vs.\ downstream accuracy across six datasets, z-score normalized per (dataset, $d$).
    Most points are along the diagonal.
    Notice that the points for
    \method (red) consistently occupy the upper-right quadrant (highest CSSI and accuracy).}
    \label{fig:cssi_vs_accuracy}
\end{figure}

\section{Experimental Results}\vspace{-3mm}
\label{section4}

We evaluate the CSSI statistic in two roles: first as a diagnostic (Sections~\ref{sec:cssi_diagnostic_main}--\ref{sec:p_ablation_main}), then as a training loss (Sections~\ref{sec:baseline_comparison}--\ref{sec:scarf_comparison}).
All experiments use publicly available OpenML tabular datasets~\cite{OpenML2013} with preprocessing from~\cite{ClsCondTabular} and 5 runs per configuration.

\subsection{CSSI as a Diagnostic Test Statistic}\vspace{-1mm}
\label{sec:cssi_diagnostic_main}

Beyond its use as a training loss, CSSI serves as a probe-free diagnostic for evaluating frozen embeddings, analogous to running a hypothesis test on the learned representation.
Table~\ref{tab:metric-comparison-main} reports Spearman $\rho$ between five probe-free metrics and linear-probe accuracy across 19 OpenML datasets for three tabular foundation models.
While kNN-10 and Silhouette achieve numerically higher $\rho$ on some configurations, neither is differentiable: kNN requires discrete neighbor assignment and Silhouette assumes convex cluster geometry.
CSSI uniquely combines (a) competitive diagnostic power ($\rho \in [+0.73, +0.92]$), (b) differentiability via sorting, and (c) explicit sensitivity control through $p$.

Figure~\ref{fig:shape-noise-main} stress-tests these metrics on 30 controlled synthetic configurations (6 shapes $\times$ 5 noise levels). Centroid-based metrics collapse on non-convex geometries ($\rho \approx 0.22$), while CSSI maintains $\rho \approx 0.67$. A permutation test confirms CSSI retains statistical power while providing exact finite-sample Type-I error control (Appendix~\ref{app:permutation-test}). Full synthetic geometry analysis is in Appendix~\ref{app:diagnostic-comparison}.

\subsection{Sensitivity Control via $p$}\vspace{-1mm}
\label{sec:p_ablation_main}

\begin{table*}[t]
\centering
\caption{\myTag{Higher $p$ concentrates gradient on hard negatives and improves accuracy.} Linear probe accuracy vs.\ generalized-mean power $p$. Low $p$ averages penalties uniformly; high $p$ focuses on the worst-separated positions (implicit hard-negative mining). \goldInText{Best} per dataset; all other hyperparameters fixed (MLP encoder, $d{=}256$, $K{=}6$, 5 seeds).}
\label{tab:p_ablation_main}
\begin{tabular}{lcccccccc}
\toprule
& $p{=}1$ & $p{=}2$ & $p{=}5$ & $p{=}10$ & $p{=}20$ & $p{=}50$ & $p{=}100$ & $p{=}200$ \\
\midrule
Adult & $.784$\tiny{$\pm$.011} & $.783$\tiny{$\pm$.015} & $.792$\tiny{$\pm$.015} & $.807$\tiny{$\pm$.013} & $.828$\tiny{$\pm$.009} & \gold $.830$\tiny{$\pm$.008} & $.826$\tiny{$\pm$.003} & $.825$\tiny{$\pm$.008} \\
Helena & $.145$\tiny{$\pm$.010} & $.138$\tiny{$\pm$.014} & $.203$\tiny{$\pm$.020} & $.223$\tiny{$\pm$.012} & $.248$\tiny{$\pm$.006} & $.242$\tiny{$\pm$.010} & \gold $.253$\tiny{$\pm$.016} & $.233$\tiny{$\pm$.008} \\
MNIST & $.563$\tiny{$\pm$.015} & $.531$\tiny{$\pm$.042} & $.680$\tiny{$\pm$.050} & $.812$\tiny{$\pm$.028} & $.819$\tiny{$\pm$.026} & \gold $.831$\tiny{$\pm$.012} & $.819$\tiny{$\pm$.010} & $.816$\tiny{$\pm$.014} \\
\bottomrule
\end{tabular}
\end{table*}

The $p$ parameter provides explicit control over the test's sensitivity profile, interpolating between average-case testing ($p{=}1$, analogous to a paired $t$-test on sorted distances) and worst-case testing ($p \to \infty$, focusing on the single worst-separated quantile).
Accuracy improves sharply from $p{=}1$ to $p{=}20$ ($+15.4$pp average gain), then plateaus at $p \in [20, 100]$ before declining slightly at $p{=}200$ (Table~\ref{tab:p_ablation_main}).
Higher $p$ concentrates gradient on the hardest margin violations, implementing implicit hard-negative mining; the practical optimum at large but finite $p$ validates the theoretical prediction that $p \to \infty$ focuses on the single worst-separated position (full analysis in Appendix~\ref{app:p_ablation}).

\subsection{From Test to Loss: Baseline Comparison}\vspace{-1mm}
\label{sec:baseline_comparison}

Having established CSSI as a valid diagnostic, we now demonstrate the testing-optimization bridge: using the same functional as a contrastive training loss.
The full training set is used for self-supervised contrastive pretraining (no labels); when a label fraction $f < 1$ is specified, an optional co-training weight $\lambda > 0$ adds supervised loss on the labeled subset.
The encoder is then frozen and a downstream classifier is trained on fixed embeddings: (i) \textbf{linear probe} (Table~\ref{tab:loss_comparison}), isolating representation quality; (ii) \textbf{deep MLP} (Table~\ref{tab:ssl_comparison}), tuned by Optuna to match T-JEPA~\citep{thimonier2024tjepa}.
We report at $f{=}0.05$ and $f{=}1.0$; accuracy for classification, RMSE for regression.
All loss variants share the same MLP+PLE architecture (256-dim, 4-layer) and hyperparameter budget (150 Optuna trials per dataset per loss). All three variants outperform both baselines in aggregate (6/7 and 5/7 wins); \method achieves lowest variance (max std $< 1.1$ vs.\ $\method_\tau$'s $24.6$ on Adult).

Table~\ref{tab:ssl_comparison} compares \method against 6 SSL baselines on 7 datasets.
Among frozen-encoder methods (excluding PTaRL/SwitchTab which use labels in encoder training, and SCARF/RaTab which fine-tune downstream), \method achieves rank $1.9$ (MLP) and $2.5$ (ResNet, behind T-JEPA's $1.7$).
Notably, \method never ranks below $3.5$ on any dataset, whereas T-JEPA collapses to rank $6$ on Higgs ($0.517$, below no-pretrain).
Unlike T-JEPA, which stores three separate networks during training (context encoder, EMA target, predictor), \method reuses a single encoder across all $K$ views, obtaining $\binom{K}{2}{=}15$ positive pairs per sample with no additional parameters (${\sim}15{\times}$ richer contrastive signal at ${\sim}3{\times}$ fewer training-time parameters).
With labels during pretraining, $\method_{\text{cotrain}}$ achieves rank $1.9$, outperforming XGBoost, CatBoost, PTaRL, and SwitchTab on 5/7 datasets.
As a diagnostic, Figure~\ref{fig:cssi_vs_accuracy} confirms that \method consistently achieves both higher CSSI and higher downstream accuracy than baselines across datasets and embedding dimensions.

\subsection{Direct Comparison with SCARF}\vspace{-1mm}
\label{sec:scarf_comparison}

We also compare \method (frozen encoder) against SCARF~\citep{bahri2021scarf} (end-to-end fine-tuned) on 11 OpenML-CC18 datasets (Appendix~\ref{app:scarf_detail}); \method wins on 7/11 despite the harder protocol.

\section{Conclusion}\vspace{-3mm}

We presented CSSI, a differentiable two-sample test statistic for embedding separability, and demonstrated the testing-to-optimization bridge it enables:

\begin{compactitem}
    \item \textbf{As a test statistic,} CSSI achieves Spearman $\rho \in [+0.73, +0.92]$ with linear-probe accuracy across three foundation-model architectures on 19 datasets (Table~\ref{tab:metric-comparison-main}), correctly identifies separability on non-convex geometries where centroid-based metrics fail (Figure~\ref{fig:shape-noise-main}), and (unlike kNN or silhouette) admits backpropagation.

    \item \textbf{As a training loss,} CSSI directly optimizes embedding quality: \method wins on 6/7 datasets at 5\% labels and 5/7 at 100\% (Table~\ref{tab:loss_comparison}), outperforms SCARF on 7/11 OpenML-CC18 benchmarks (Appendix~\ref{app:scarf_detail}), and achieves rank $1.9$ (MLP) against T-JEPA and five SSL baselines (Table~\ref{tab:ssl_comparison}), all without labels during encoder training.

    \item \textbf{Sensitivity control via $p$.} The generalized-mean power interpolates between average-case ($p{=}1$, $t$-test analogue) and worst-case ($p{\to}\infty$, $W_\infty$ analogue) testing, with the practical optimum at $p \in [20, 100]$ (Table~\ref{tab:p_ablation_main}). This control is agnostic to encoder architecture (MLP, ResNet, Transformer), label fraction, and downstream protocol.
\end{compactitem}

\section*{Impact Statement}
This work advances representation learning methodology. We foresee no specific negative societal consequences.

\FloatBarrier

\bibliography{bibliography}

@inproceedings{wu2024switchtab,
  title={Switchtab: Switched autoencoders are effective tabular learners},
  author={Wu, Jing and Chen, Suiyao and Zhao, Qi and Sergazinov, Renat and Li, Chen and Liu, Shengjie and Zhao, Chongchao and Xie, Tianpei and Guo, Hanqing and Ji, Cheng and others},
  booktitle={Proceedings of the AAAI conference on artificial intelligence},
  volume={38},
  number={14},
  pages={15924--15933},
  year={2024}
}

@article{bardes2021vicreg,
  title={Vicreg: Variance-invariance-covariance regularization for self-supervised learning},
  author={Bardes, Adrien and Ponce, Jean and LeCun, Yann},
  journal={arXiv preprint arXiv:2105.04906},
  year={2021}
}

@inproceedings{eo2025representation,
  title={Representation space augmentation for effective self-supervised learning on tabular data},
  author={Eo, Moonjung and Lee, Kyungeun and Cho, Hye-Seung and Kim, Dongmin and Sim, Ye Seul and Lim, Woohyung},
  booktitle={Proceedings of the AAAI Conference on Artificial Intelligence},
  volume={39},
  number={11},
  pages={11625--11633},
  year={2025}
}

@article{OpenML2013,
      author = {Joaquin Vanschoren and Jan N. van Rijn and Bernd Bischl and Luis Torgo},
      title = {OpenML: networked science in machine learning},
      journal = {SIGKDD Explorations},
      volume = {15},
      number = {2},
      year = {2013},
      pages = {49-60},
      url = {http://doi.acm.org/10.1145/2641190.264119},
      doi = {10.1145/2641190.2641198},
      publisher = {ACM}
    }

@Article{ClsCondTabular, 
    title = {Tabular Data Contrastive Learning via Class-Conditioned and Feature-Correlation Based Augmentation}, 
    author = {Wei Cui and Rasa Hosseinzadeh and Junwei Ma and Tongzi Wu and Yi Sui and Keyvan Golestan}, 
    journal = {arXiv preprint arXiv:2404.17489}, 
    year = {2024}
}

@article{hollmann2025accurate,
  title={Accurate predictions on small data with a tabular foundation model},
  author={Hollmann, Noah and M{\"u}ller, Samuel and Purucker, Lennart and Krishnakumar, Arjun and K{\"o}rfer, Max and Hoo, Shi Bin and Schirrmeister, Robin Tibor and Hutter, Frank},
  journal={Nature},
  volume={637},
  number={8045},
  pages={319--326},
  year={2025},
  publisher={Nature Publishing Group UK London}
}

@article{borisov2022deep,
  title={Deep neural networks and tabular data: A survey},
  author={Borisov, Vadim and Leemann, Tobias and Se{\ss}ler, Kathrin and Haug, Johannes and Pawelczyk, Martin and Kasneci, Gjergji},
  journal={IEEE transactions on neural networks and learning systems},
  year={2022},
  publisher={IEEE}
}

@inproceedings{goyal2020drocc,
  title={DROCC: Deep robust one-class classification},
  author={Goyal, Sachin and Raghunathan, Aditi and Jain, Moksh and Simhadri, Harsha Vardhan and Jain, Prateek},
  booktitle={International conference on machine learning},
  pages={3711--3721},
  year={2020},
  organization={PMLR}
}

@article{kukleva2023temperature,
  title={Temperature schedules for self-supervised contrastive methods on long-tail data},
  author={Kukleva, Anna and B{\"o}hle, Moritz and Schiele, Bernt and Kuehne, Hilde and Rupprecht, Christian},
  journal={arXiv preprint arXiv:2303.13664},
  year={2023}
}

@article{bahri2021scarf,
  title={Scarf: Self-supervised contrastive learning using random feature corruption},
  author={Bahri, Dara and Jiang, Heinrich and Tay, Yi and Metzler, Donald},
  journal={arXiv preprint arXiv:2106.15147},
  year={2021}
}

@article{yoon2020vime,
  title={Vime: Extending the success of self-and semi-supervised learning to tabular domain},
  author={Yoon, Jinsung and Zhang, Yao and Jordon, James and Van der Schaar, Mihaela},
  journal={Advances in neural information processing systems},
  volume={33},
  pages={11033--11043},
  year={2020}
}

@article{lee2024b,
  title={Binning as a pretext task: Improving self-supervised learning in tabular domains},
  author={Lee, Kyungeun and Sim, Ye Seul and Cho, Hye-Seung and Eo, Moonjung and Yoon, Suhee and Yoon, Sanghyu and Lim, Woohyung},
  journal={arXiv preprint arXiv:2405.07414},
  year={2024}
}

@article{ucar2021subtab,
  title={Subtab: Subsetting features of tabular data for self-supervised representation learning},
  author={Ucar, Talip and Hajiramezanali, Ehsan and Edwards, Lindsay},
  journal={Advances in Neural Information Processing Systems},
  volume={34},
  pages={18853--18865},
  year={2021}
}

@article{oord2018representation,
  title={Representation learning with contrastive predictive coding},
  author={Oord, Aaron van den and Li, Yazhe and Vinyals, Oriol},
  journal={arXiv preprint arXiv:1807.03748},
  year={2018}
}

@article{guan2021dsi,
  title={A novel intrinsic measure of data separability},
  author={Guan, Shuyue and Loew, Murray},
  journal={Applied Intelligence},
  volume={52},
  number={16},
  pages={19289--19302},
  year={2022},
  publisher={Springer}
}

@article{guan2020dsi,
  title={Data separability for neural network classifiers and the development of a separability index},
  author={Guan, Shuyue and Loew, Murray},
  journal={arXiv preprint arXiv:2005.13120},
  year={2020}
}

@inproceedings{shi2023understanding,
  title={Understanding and Generalizing Contrastive Learning from the Inverse Optimal Transport Perspective},
  author={Shi, Liangliang and Zhang, Gu and Zhen, Haoyu and Fan, Jintao and Yan, Junchi},
  booktitle={International Conference on Machine Learning},
  pages={31408--31421},
  year={2023},
  organization={PMLR}
}

@inproceedings{chen2024contrastive_ot,
  title={Your Contrastive Learning Problem is Secretly a Distribution Alignment Problem},
  author={Chen, Zihao and Lin, Chi-Heng and Liu, Ran and Xiao, Jingyun and Dyer, Eva L},
  booktitle={Advances in Neural Information Processing Systems},
  year={2024}
}

@inproceedings{wang2020understanding,
  title={Understanding contrastive representation learning through alignment and uniformity on the hypersphere},
  author={Wang, Tongzhou and Isola, Phillip},
  booktitle={International Conference on Machine Learning},
  pages={9929--9939},
  year={2020},
  organization={PMLR}
}

@inproceedings{chuang2020debiased,
  title={Debiased contrastive learning},
  author={Chuang, Ching-Yao and Robinson, Joshua and Lin, Yen-Chen and Torralba, Antonio and Jegelka, Stefanie},
  booktitle={Advances in Neural Information Processing Systems},
  volume={33},
  pages={8765--8775},
  year={2020}
}

@inproceedings{thimonier2024tjepa,
  title={Tabular Data Pre-Training via Joint Embedding Predictive Architecture},
  author={Thimonier, Hugo and De Melo Costa, Jose Lucas and Popineau, Fabrice and Rimmel, Arpad and Doan, Bich-Lien},
  booktitle={International Conference on Learning Representations},
  year={2025}
}

@inproceedings{liu2020deep_kernel,
  title={Learning deep kernels for non-parametric two-sample tests},
  author={Liu, Feng and Xu, Wenkai and Lu, Jie and Zhang, Guangquan and Gretton, Arthur and Sutherland, Danica J.},
  booktitle={International Conference on Machine Learning},
  pages={6316--6326},
  year={2020},
  organization={PMLR}
}
\bibliographystyle{icml2026}

\appendix
\onecolumn
\newpage
\begin{center}
\Large \textbf{Appendix}
\end{center}
\vspace{1em}


\section{CSSI as a Diagnostic: Comparison to Alternative Test Statistics}
\label{app:diagnostic-comparison}

CSSI is a differentiable two-sample test statistic that measures whether positive (within-class) and negative (between-class) embedding distances are separable. Beyond its use as a training loss, CSSI serves as a probe-free diagnostic for evaluating frozen embeddings, analogous to running a hypothesis test on the learned representation. We validate the diagnostic power of this test via two experiments: (1) a metric comparison on real foundation-model embeddings, and (2) a controlled synthetic-geometry power analysis.

\subsection{Metric comparison on foundation-model embeddings}

Results are presented in Table~\ref{tab:metric-comparison-main} (Section~\ref{sec:cssi_diagnostic_main}).

\subsection{Synthetic geometry power analysis}

\begin{figure}[!htbp]
  \centering
  \includegraphics[width=0.85\textwidth]{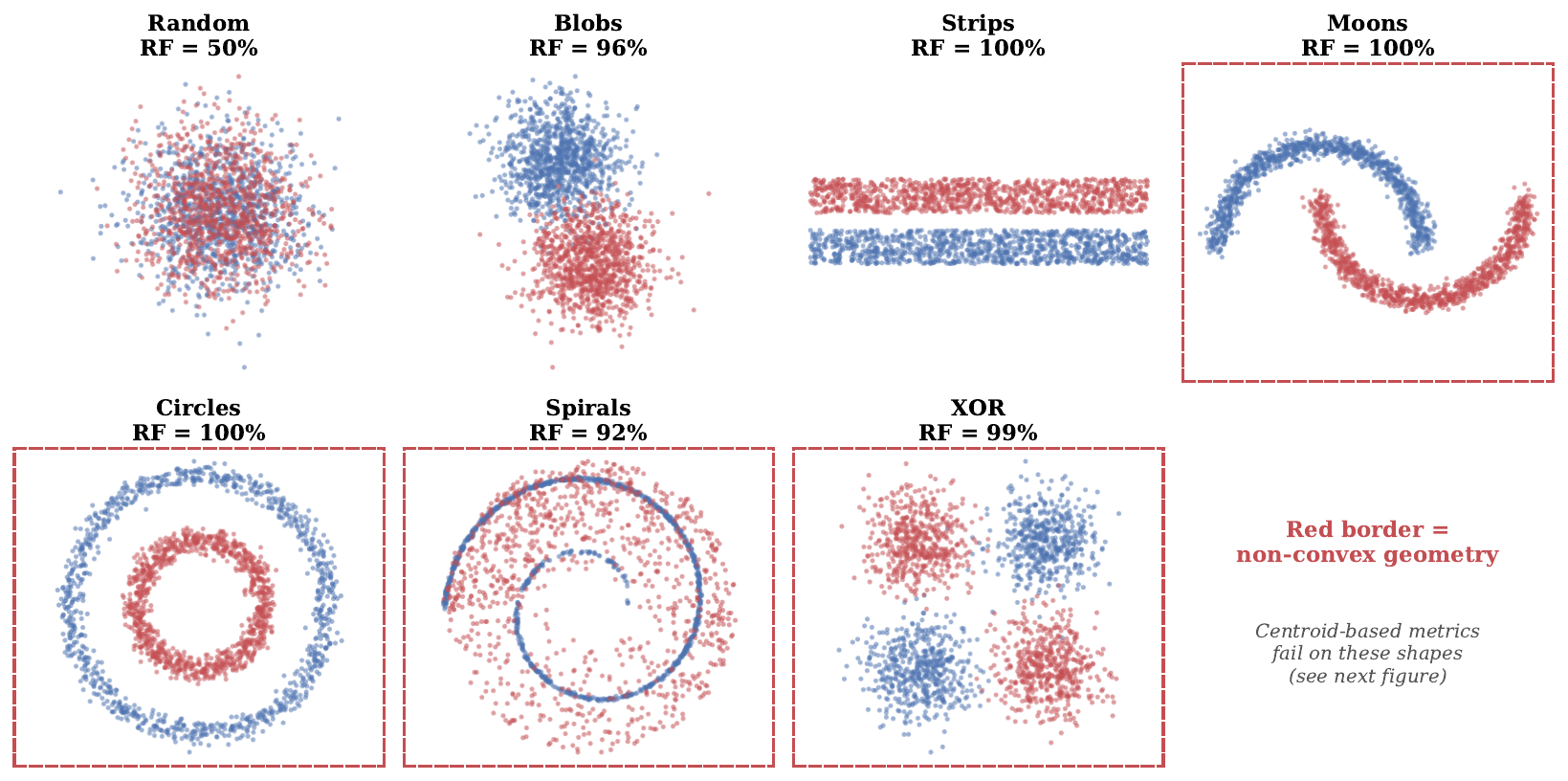}
  \caption{\textbf{Geometry zoo:} Seven controlled 2D binary-classification geometries (1{,}000 points per class). Dashed red borders mark non-convex geometries where centroid-based metrics fail. All shapes except Random are separable (RF accuracy $\geq 0.92$).}
  \label{fig:geometry-zoo}
\end{figure}

\begin{figure}[!htbp]
  \centering
  \includegraphics[width=0.95\textwidth]{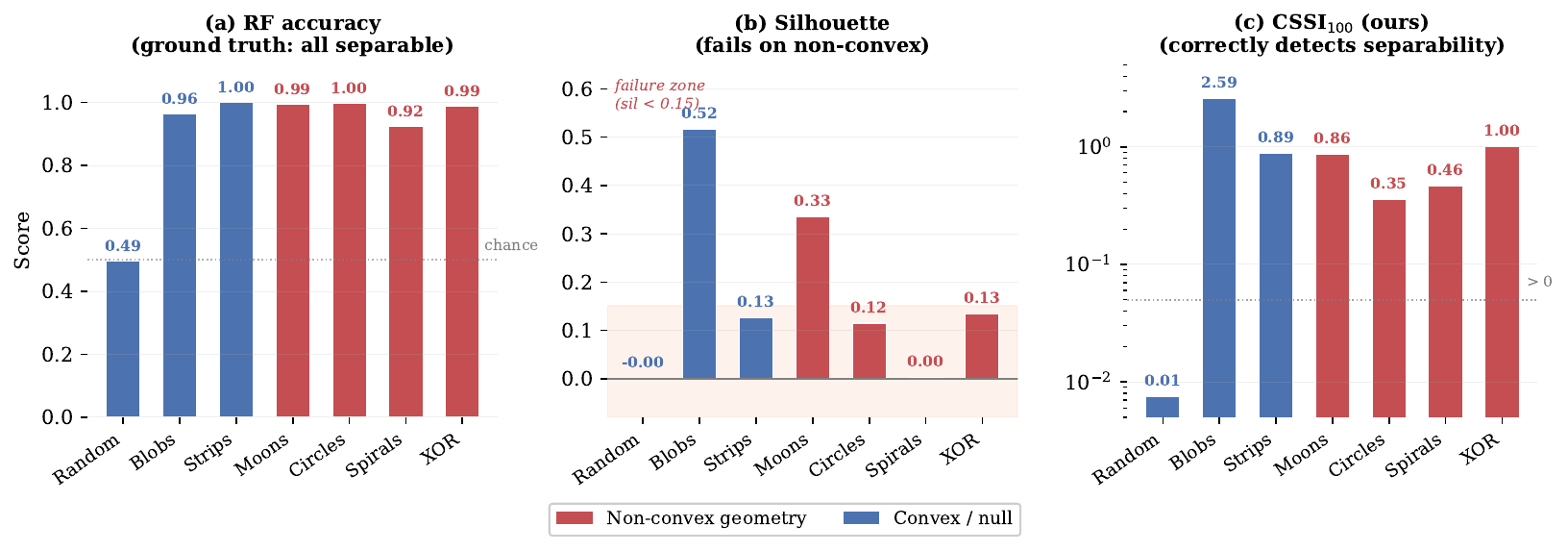}
  \caption{\textbf{Silhouette fails on non-convex geometries; CSSI does not.}
  (a)~Random Forest accuracy confirms all shapes (except Random) are separable.
  (b)~Silhouette scores non-convex shapes in the failure zone ($< 0.15$), incorrectly reporting ``not separable.''
  (c)~CSSI$_{100}$ correctly assigns high values to all separable shapes regardless of convexity (log scale; threshold line at $>0$).
  Red bars = non-convex geometry; blue = convex or null.}
  \label{fig:geometry-metric-comparison}
\end{figure}

\begin{figure}[!htbp]
  \centering
  \includegraphics[width=0.7\textwidth]{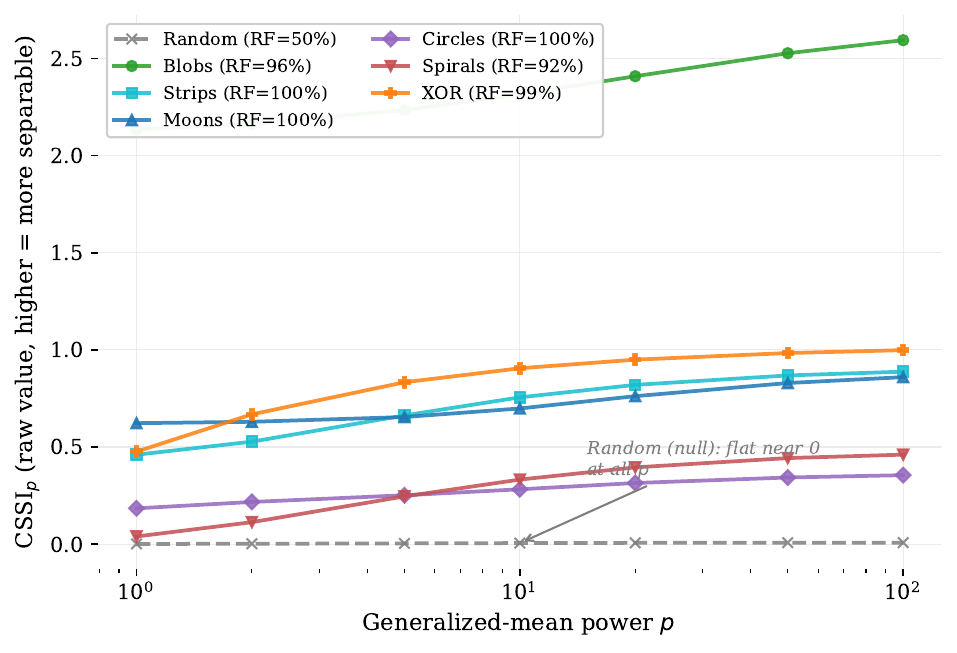}
  \caption{\textbf{CSSI$_p$ sensitivity to the generalized-mean power $p$.}
  Each curve shows raw CSSI$_p$ as $p$ increases (log-scale x-axis); higher values indicate stronger separability.
  Higher $p$ focuses the statistic on the hardest quantile position; all separable shapes exhibit monotone increase, while the null case (Random, dashed gray) remains flat near zero at all $p$.}
  \label{fig:geometry-psensitivity}
\end{figure}

Figure~\ref{fig:geometry-zoo} shows seven controlled 2D class geometries used to stress-test separability metrics. On convex geometries (Blobs, Strips) all metrics agree. On non-convex geometries (Circles: Sil$=$0.12, RF$=$1.00; Spirals: Sil$=$0.00, RF$=$0.92; XOR: Sil$=$0.13, RF$=$0.99), Silhouette under-reports separability (Figure~\ref{fig:geometry-metric-comparison}b), while CSSI$_{100}$ correctly assigns high values to all separable shapes regardless of convexity (Figure~\ref{fig:geometry-metric-comparison}c). The $p$-sensitivity analysis (Figure~\ref{fig:geometry-psensitivity}) confirms that increasing $p$ monotonically sharpens the separability signal across all geometries.

Figure~\ref{fig:shape-noise-main} (Section~\ref{sec:cssi_diagnostic_main}) scales this analysis to 30 configurations (6 shapes $\times$ 5 noise levels), computing Spearman $\rho$ against Random Forest accuracy as ground truth. Centroid-based metrics collapse ($\rho \approx +0.22$) while distributional metrics including CSSI remain robust ($\rho \in [+0.63, +0.68]$). The kNN-10 accuracy baseline achieves $\rho = 0.94$ but is non-differentiable, precluding its use as a training loss.

\FloatBarrier

\subsection{Permutation Test: Formal Type-I Error Control}
\label{app:permutation-test}

To validate that CSSI functions as a proper test statistic, we conduct a permutation test.
Under $H_0$: positive/negative labels are exchangeable (no class separation).
We pool all pairwise distances, randomly reassign labels, and recompute CSSI $2{,}000$ times to construct the null distribution.
The p-value is the fraction of permuted values exceeding the observed CSSI (one-sided, right tail: higher CSSI = more separation).

\begin{figure}[!htbp]
  \centering
  \includegraphics[width=\textwidth]{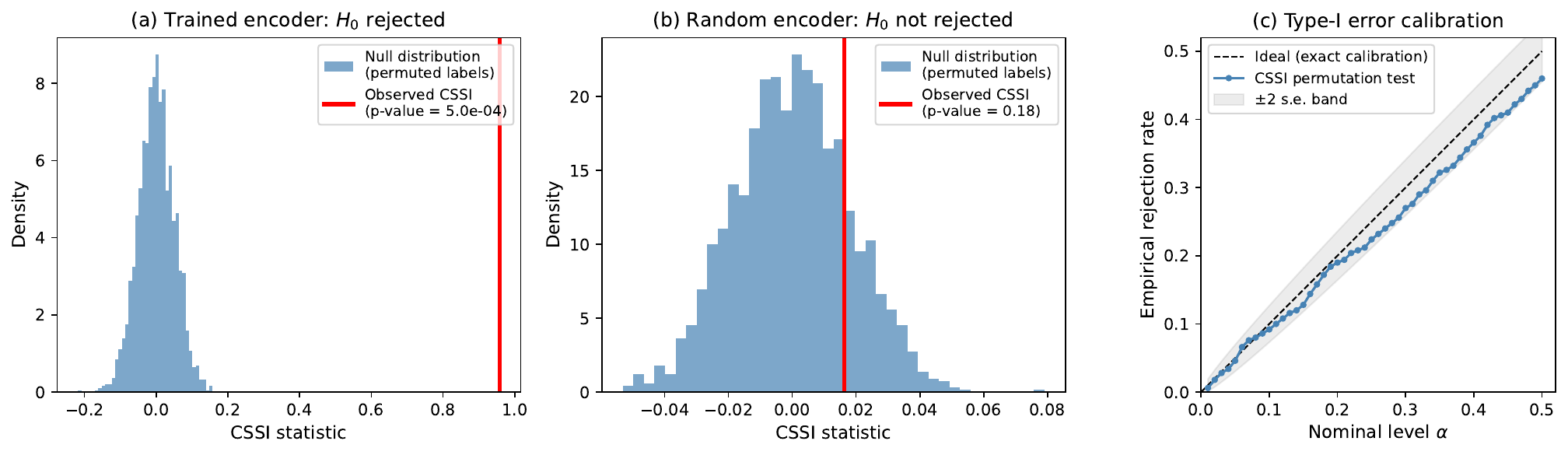}
  \caption{\myTag{CSSI permutation test.}
  (a)~Trained encoder: observed CSSI lies far right of the null ($p < 0.001$), correctly detecting separation.
  (b)~Random encoder: observed CSSI falls within null ($p = 0.18$), correctly failing to reject $H_0$.
  (c)~Calibration: empirical rejection rate vs.\ nominal $\alpha$ across 500 $H_0$ runs tracks the diagonal within $\pm 2$ s.e., confirming exact finite-sample Type-I error control.}
  \label{fig:permutation-test}
\end{figure}

Figure~\ref{fig:permutation-test} confirms: (a)~CSSI has statistical power to detect genuine class separation; (b)~it does not hallucinate separation under the null; (c)~the permutation framework provides exact finite-sample Type-I error control at any nominal $\alpha$.
This validates the testing interpretation: the same functional used as a training loss (Section~\ref{sec:baseline_comparison}) is also a formally valid hypothesis test statistic.

\paragraph{Consistency.}
Under $H_1$ (population $\mathrm{CSSI}_1 := \mathbb{E}[D^-] - \mathbb{E}[D^+] > 0$), bounded distances ($\ell_2$-normalized embeddings give $d \in [0,4]$) and the law of large numbers yield $\widehat{\mathrm{CSSI}}_1 \to \mathrm{CSSI}_1 > 0$.
Under $H_0$, exchangeability of positive/negative labels forces $\mathbb{E}_{\mathrm{perm}}[\widehat{\mathrm{CSSI}}_1] = 0$ with finite variance, so the permutation null concentrates at zero.
Hence the permutation p-value tends to $0$ under $H_1$ (power $\to 1$) and is exactly uniform on $[0,1]$ under $H_0$, empirically confirmed by panel~(c).
The test is consistent against all alternatives where the negative distance distribution has strictly larger mean than the positive, the natural separation condition in contrastive learning.

\section{Ablation: Generalized-Mean Power $p$ (Extended)}
\label{app:p_ablation}

Results are in Table~\ref{tab:p_ablation_main} (Section~\ref{sec:p_ablation_main}).
Setup: $p \in \{1, 2, 5, 10, 20, 50, 100, 200\}$ across three datasets with 5 seeds each, holding all other hyperparameters fixed (MLP encoder, $d{=}256$, batch size 512, $K{=}6$ views, 500 epochs). Downstream: frozen linear probe.

The slight decline at $p{=}200$ ($-0.5$ to $-1.9$pp vs.\ optimum) indicates that extremely large $p$ over-focuses on individual outlier positions, reducing gradient diversity.
Seed-to-seed variance also decreases with $p$: on Adult, std drops from $0.015$ ($p{=}2$) to $0.003$ ($p{=}100$); on MNIST, from $0.042$ to $0.010$.
The per-dataset optima ($p{=}50$ for Adult and MNIST, $p{=}100$ for Helena) are consistent with our Bayesian HPO selecting $p{=}100$.

\section{Training Stability and Collapse Analysis}
\label{app:collapse_analysis}

\begin{figure}[!htbp]
      \centering
      \begin{subfigure}[t]{0.85\columnwidth}
          \centering
          \includegraphics[width=\linewidth]{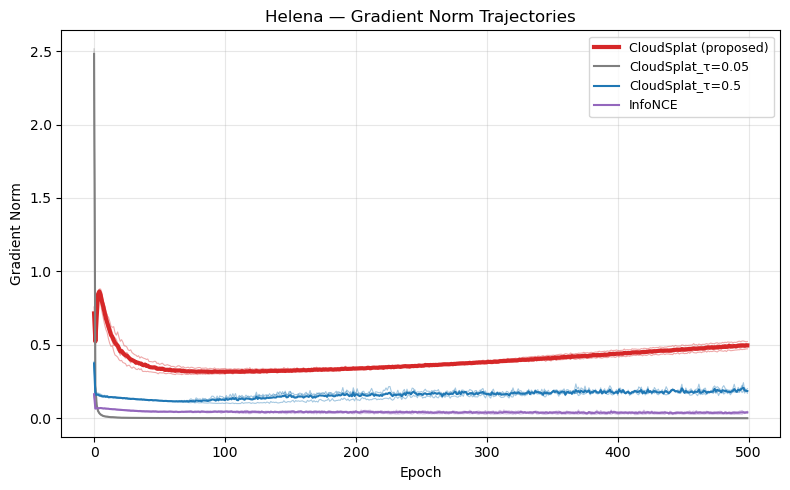}
          \caption{Gradient norm}
          \label{fig:grad_norm}
      \end{subfigure}
      \vspace{0.3em}
      \begin{subfigure}[t]{0.85\columnwidth}
          \centering
          \includegraphics[width=\linewidth]{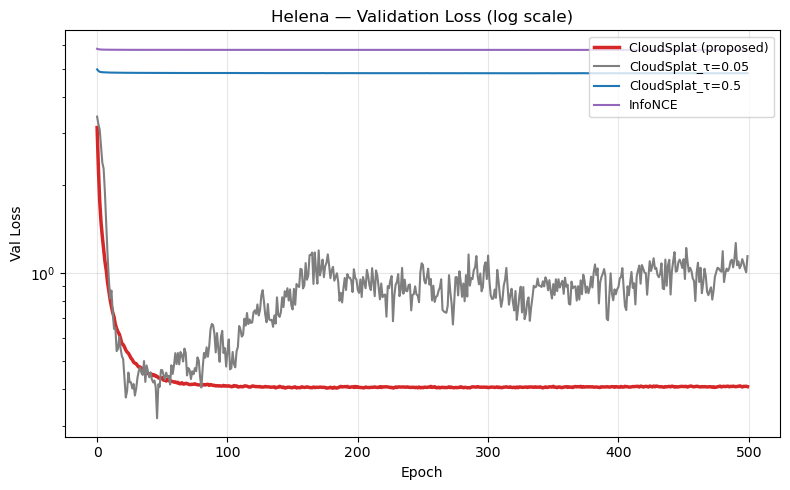}
          \caption{Validation loss (log scale)}
          \label{fig:val_loss}
      \end{subfigure}
      \caption{\myTag{CloudSplat maintains gradient signal and loss convergence.} InfoNCE and $\tau{=}0.5$ produce
  near-zero gradients; $\tau{=}0.05$ is unstable.}
      \label{fig:gradient_analysis}
\end{figure}

\begin{figure}[!htbp]
  \centering
  \includegraphics[width=0.85\textwidth]{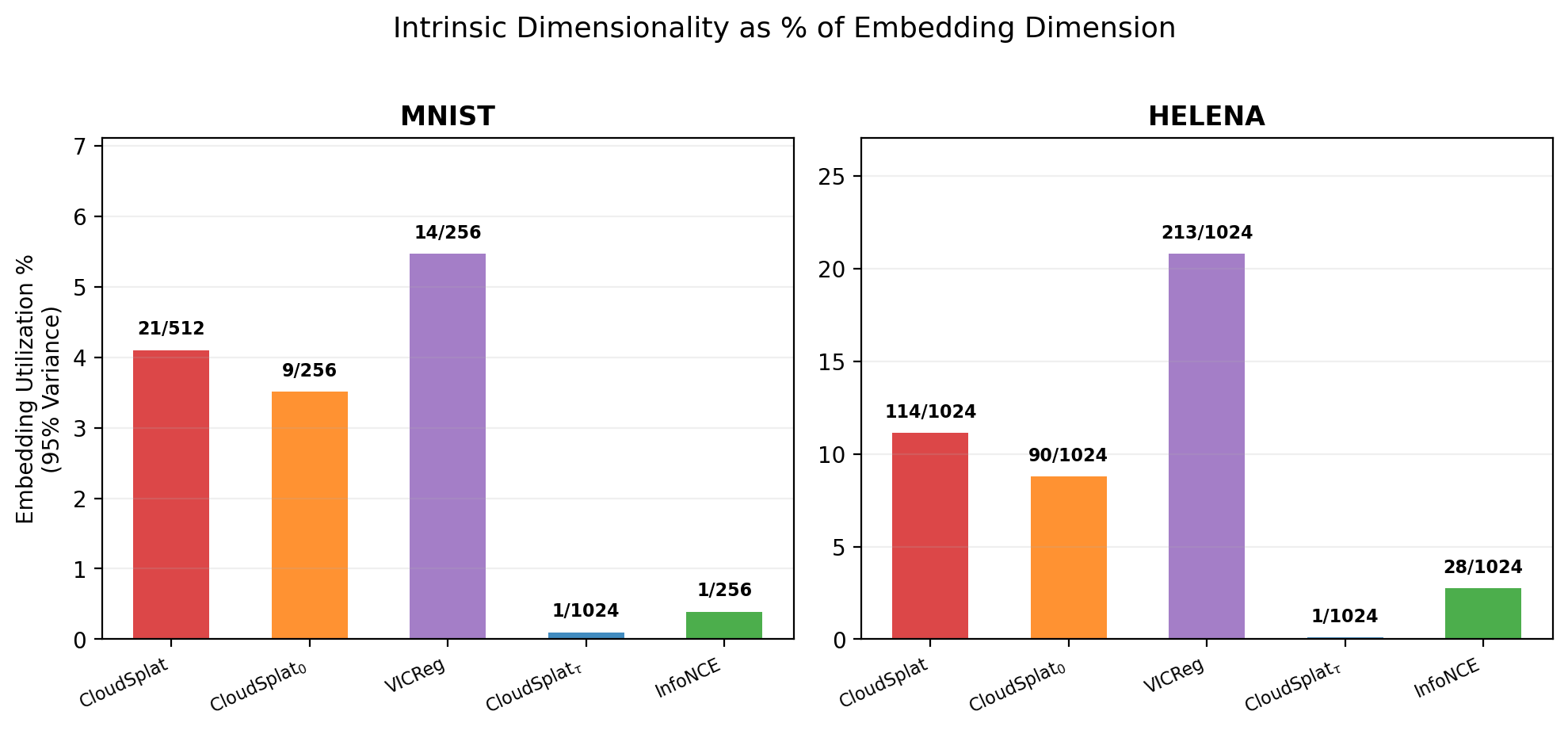}
  \caption{\myTag{Collapse analysis:} PCA components for 95\% variance as percentage of embedding dimension $d$.
  Without VICReg regularization, $\method_\tau$ and InfoNCE collapse to 1 dimension.
  \method uses VICReg to prevent collapse (21/512 on MNIST, 114/1024 on Helena) while its distributional contrastive objective ensures the utilized dimensions remain discriminative (Table~\ref{tab:ssl_comparison}).}
  \label{fig:intrinsic_dim_main}
\end{figure}

\section{SCARF Comparison: Per-Dataset Results}
\label{app:scarf_detail}

\begin{table*}[t]
\centering
\caption{\myTag{\method is accurate}: Test accuracy (\%) on OpenML-CC18 datasets.
\method wins on 7/11 completed datasets.
\goldInText{Best} and \silverInText{2nd best} per dataset.
SCARF variants: contrastive (SCARF), autoencoder-based (SCARF AE = SCARF corruption + reconstruction; AE + Gauss.\ = Gaussian noise + reconstruction; AE clean = no corruption), and discriminative (SCARF disc.\ = binary clean-vs-corrupt classifier).}
\label{tab:scarf_comparison}
\resizebox{\textwidth}{!}{%
\begin{tabular}{rl|ccccccc|c}
\toprule
\textbf{ID} & \textbf{Dataset} & \textbf{No pretrain} & \textbf{SCARF} & \textbf{SCARF AE} & \textbf{AE + Gauss.} & \textbf{AE (clean)} & \textbf{SCARF disc.} & \textbf{XGBoost} & \textbf{\method$^\ddagger$} \\
\midrule
6     & letter             & 94.69 & \silver 95.75 & 94.60 & 94.56 & 94.36 & 95.10 & 88.01 & \gold 96.08 \\
28    & optdigits          & 97.56 & \gold 97.88 & 97.63 & \silver 97.76 & 97.44 & 97.55 & 97.29 & 96.44 \\
31    & credit\_g          & 73.55 & 73.86 & 73.30 & 72.68 & 72.92 & 71.92 & \gold 76.38 & \silver 76.00 \\
32    & pendigits          & 98.95 & \gold 99.25 & 98.81 & 98.82 & 98.89 & 98.90 & 98.39 & \silver 99.00 \\
37    & diabetes           & 75.21 & 75.36 & 75.15 & 75.58 & 75.57 & 74.58 & \silver 76.47 & \gold 83.12 \\
44    & spambase           & 93.40 & 94.46 & 93.53 & 93.45 & 93.49 & 93.55 & \silver 94.54 & \gold 95.11 \\
151   & electricity        & 82.77 & \silver 83.55 & 82.69 & 82.67 & 82.34 & 83.18 & 83.27 & \gold 88.79 \\
1461   & connect\_4         & \silver 83.38 & 82.97 & 83.29 & 83.17 & 83.26 & 83.17 & 74.11 & \gold 83.51 \\
40966 & mice\_protein      & 98.44 & \gold 98.77 & 98.21 & 98.46 & \silver 98.68 & 97.87 & 97.05 & 89.81 \\
40975 & car                & 95.27 & \silver 97.26 & 96.86 & 97.02 & 96.76 & 96.70 & 95.87 & \gold 99.71 \\
40984 & segment            & 90.56 & 91.97 & 90.32 & 90.46 & 90.53 & 90.69 & \silver 92.66 & \gold 93.51 \\
\midrule
\multicolumn{2}{l|}{\textbf{\method wins}} & \multicolumn{8}{c}{7 / 11  datasets} \\
\bottomrule
\end{tabular}%
}

\vspace{0.3em}
{\footnotesize
$^\ddagger$~\method uses frozen encoder $+$ downstream MLP classifier on fixed embeddings.
All other methods use end-to-end fine-tuning of encoder $+$ 2-layer MLP head.}
\end{table*}

\method (frozen encoder) outperforms SCARF~\citep{bahri2021scarf} (end-to-end fine-tuned) on 7/11 OpenML-CC18 datasets, with notable gains on diabetes ($+7.8\%$), electricity ($+5.2\%$), and car ($+2.5\%$).
The main failure is mice\_protein ($89.8$ vs.\ $98.8$), attributable to its small size ($n{=}1{,}080$) and high class count (8 classes) starving the positive distribution.

\section{Notation}
\label{app:notation}

\begin{table}[h]
\centering
\caption{Symbols and notation used throughout.}
\label{tab:notation}
\small
\begin{tabular}{cl}
\toprule
\textbf{Symbol} & \textbf{Description} \\
\midrule
$B$ & Batch size \\
$K$ & Number of views (1 clean + $K{-}1$ corrupted) \\
$d$ & Input feature dimensionality \\
$D$ & Embedding dimensionality \\
$s_{i,j}$ & Cosine similarity between embeddings $i$ and $j$ \\
$\tau$ & Temperature (standard InfoNCE) \\
$\tau_{\text{num}}, \tau_{\text{denom}}$ & Decoupled temperatures (positive, negative) \\
$d^+_{(k)}, d^-_{(k)}$ & $k$-th sorted positive/negative distance \\
$m$ & Margin in \method loss \\
$p$ & Generalized mean power \\
$N_{\text{pairs}}$ & Matched cardinality ($B$ or $\binom{K}{2}B$) \\
$\rho$ & Base corruption rate \\
$\sigma$ & Corruption spread across views \\
$\eta$ & Noise scale for Gaussian perturbation \\
$\lambda_{\text{var}}, \lambda_{\text{cov}}$ & VICReg regularization weights \\
$F_+, F_-$ & CDFs of positive/negative distances \\
$F_+^{-1}, F_-^{-1}$ & Quantile functions of positive/negative distances \\
$\mathcal{W}_p^m$ & Penalized Wasserstein functional (Eq.~\ref{eq:dsi_loss}) \\
$\alpha(L)$ & Margin-violation fraction \\
\bottomrule
\end{tabular}
\end{table}


\begin{algorithm}[t]
\caption{\methodMV: Multi-View Distributional Margin Loss}
\label{alg:multi-cloudsplat}
\begin{algorithmic}[1]

\REQUIRE Batch of latent representations $\mathbf{H} = \{h_i\}_{i=1}^{B} \in \mathbb{R}^{B \times D}$; number of views $K$; base corruption rate $\rho$; corruption spread $\sigma$; noise scale $\eta$; margin $m$; power $p$; VICReg weights $\lambda_{\text{var}}, \lambda_{\text{cov}}$

\ENSURE Scalar loss $\mathcal{L}_{\text{MultiCSplat}}$

\STATE

\STATE \textbf{// Step 1: Generate $K$ views (1 clean + $K{-}1$ corrupted)}
\STATE $\mathbf{V}^{(0)} \leftarrow \mathbf{H}$ \hfill $\triangleright$ \textit{Clean view}
\FOR{$k = 1$ \TO $K - 1$}
    \IF{$K = 2$}
        \STATE $\alpha_k \leftarrow \rho$ \hfill $\triangleright$ \textit{Single corrupted view: use base rate}
    \ELSE
        \STATE $\alpha_k \leftarrow \rho \cdot \left(1 - \sigma + \frac{2\sigma(k-1)}{K-2}\right)$ \hfill $\triangleright$ \textit{Rates in $[\rho(1{-}\sigma),\;\rho(1{+}\sigma)]$}
    \ENDIF
    \STATE $\mathbf{M}^{(k)} \sim \text{Bernoulli}(\alpha_k)^{B \times D}$ \hfill $\triangleright$ \textit{Binary corruption mask}
    \STATE $\boldsymbol{\epsilon}^{(k)} \sim \mathcal{N}(0, \eta^2 \mathbf{I})^{B \times D}$ \hfill $\triangleright$ \textit{Gaussian noise}
    \STATE $\mathbf{V}^{(k)} \leftarrow \mathbf{H} + \mathbf{M}^{(k)} \odot \boldsymbol{\epsilon}^{(k)}$ \hfill $\triangleright$ \textit{Corrupted view}
\ENDFOR

\STATE

\STATE \textbf{// Step 2: Encode all views through shared backbone and projection head}
\FOR{$k = 0$ \TO $K - 1$}
    \STATE $\mathbf{Z}^{(k)} \leftarrow g_\phi\bigl(f_\theta(\mathbf{V}^{(k)})\bigr) \in \mathbb{R}^{B \times D'}$ \hfill $\triangleright$ \textit{$f_\theta$: encoder, $g_\phi$: projection head}
    \STATE $\hat{z}_i^{(k)} \leftarrow z_i^{(k)} \;/\; \|z_i^{(k)}\|_2 \quad \forall\, i \in \{1, \ldots, B\}$ \hfill $\triangleright$ \textit{Row-wise $\ell_2$-normalization}
\ENDFOR

\STATE

\STATE \textbf{// Step 3: Positive distances over all $\binom{K}{2}$ view pairs}
\STATE $\mathcal{D}_{\text{pos}} \leftarrow \varnothing$
\FOR{$a = 0$ \TO $K - 1$}
    \FOR{$b = a + 1$ \TO $K - 1$}
        \FOR{$i = 1$ \TO $B$}
            \STATE $\mathcal{D}_{\text{pos}} \leftarrow \mathcal{D}_{\text{pos}} \cup \bigl\{ \|\hat{z}_i^{(a)} - \hat{z}_i^{(b)}\|^2 \bigr\}$ \hfill $\triangleright$ \textit{Same sample, different views}
        \ENDFOR
    \ENDFOR
\ENDFOR
\STATE $|\mathcal{D}_{\text{pos}}| = \binom{K}{2} \cdot B$

\STATE

\STATE \textbf{// Step 4: Negative distances (clean vs.\ first corrupted view)}
\STATE $\mathcal{D}_{\text{neg}} \leftarrow \bigl\{ \|\hat{z}_i^{(0)} - \hat{z}_j^{(1)}\|^2 : i \neq j \bigr\}$ \hfill $\triangleright$ \textit{$B(B{-}1)$ cross-sample pairs}
\STATE Subsample $|\mathcal{D}_{\text{pos}}|$ elements from $\mathcal{D}_{\text{neg}}$ uniformly \hfill $\triangleright$ \textit{Match cardinalities for $W_p$}

\STATE

\STATE \textbf{// Step 5: Sort-based exact 1D Wasserstein with margin}
\STATE $\mathbf{d}^+ \leftarrow \text{Sort}(\mathcal{D}_{\text{pos}})$ \hfill $\triangleright$ \textit{Ascending order}
\STATE $\mathbf{d}^- \leftarrow \text{Sort}(\mathcal{D}_{\text{neg}})$ \hfill $\triangleright$ \textit{Ascending order}
\STATE $\mathcal{L}_{\text{CSplat}} \leftarrow \left( \frac{1}{|\mathcal{D}_{\text{pos}}|} \sum_{k=1}^{|\mathcal{D}_{\text{pos}}|} \bigl[\text{softplus}(\,d^+_k - d^-_k + m)\bigr]^p \right)^{1/p}$ \hfill $\triangleright$ \textit{Generalized mean, $W_p$ norm}

\STATE

\STATE \textbf{// Step 6: VICReg regularization (averaged over $K$ views, on unnormalized $\mathbf{Z}$)}
\STATE $\mathcal{L}_{\text{var}} \leftarrow \frac{1}{K} \sum_{k=0}^{K-1} \frac{1}{D'} \sum_{d=1}^{D'} \max\!\left(0,\; 1 - \sqrt{\text{Var}[\mathbf{Z}^{(k)}_{:,d}] + \epsilon}\right)$
\STATE $\mathcal{L}_{\text{cov}} \leftarrow \frac{1}{K} \sum_{k=0}^{K-1} \frac{1}{D'^2} \sum_{d \neq d'} \bigl[\text{Cov}(\mathbf{Z}^{(k)})_{d,d'}\bigr]^2$

\STATE

\STATE \textbf{// Total loss}
\STATE $\mathcal{L}_{\text{MultiCSplat}} \leftarrow \mathcal{L}_{\text{CSplat}} + \lambda_{\text{var}} \cdot \mathcal{L}_{\text{var}} + \lambda_{\text{cov}} \cdot \mathcal{L}_{\text{cov}}$

\RETURN $\mathcal{L}_{\text{MultiCSplat}}$

\end{algorithmic}
\end{algorithm}


\end{document}